\documentclass[11pt]{article} 
\usepackage{listings}
\usepackage[most]{tcolorbox}
\usepackage{algorithm}
\usepackage{algpseudocode}
\usepackage{xspace}
\newcommand{\ourmodel}{\textsc{OPSDM}\xspace}
\usepackage{makecell}
\usepackage{amssymb}
\usepackage[english]{babel}
\usepackage[a4paper,margin=1in]{geometry} 
\usepackage{authblk} 
\usepackage[colorlinks=true, linkcolor=black, citecolor=black, urlcolor=blue, filecolor=blue,breaklinks=true]{hyperref} 
\usepackage{setspace} 
\usepackage{lineno} 

\usepackage{csquotes} 
\usepackage{ragged2e}
\usepackage{array} 
\usepackage{wrapfig}
\usepackage[no-math]{fontspec}
\usepackage{amsmath}
\usepackage{wrapfig}
\usepackage[capitalise, noabbrev, nameinlink]{cleveref}
\usepackage[labelsep=period]{caption} 
\crefdefaultlabelformat{#2#1#3}
\Crefname{figure}{Figure}{Figures}
\Crefname{table}{Table}{Tables}
\Crefname{section}{\textbf{Section}}{\textbf{Sections}}

\usepackage{graphicx}
\graphicspath{{./main_figs/}{./supplement/suppl_figs/}} 
\DeclareGraphicsExtensions{.pdf,.jpeg,.JPG,.png,.PNG, .eps, .tiff}
\usepackage{subcaption} 
\DeclareCaptionLabelFormat{bold}{{(#2)}} 
\newcommand{\labelphantom}[1]{
  \parbox{0pt}{\phantomsubcaption\label{#1}}%
}
\usepackage{pgffor} 
\usepackage{alphalph} 
\usepackage[labelfont=bf, textfont=bf, singlelinecheck=off, textfont=footnotesize]{caption} 
\usepackage{booktabs}
\usepackage{multirow}
\usepackage{rotating}

\newcommand{\generateFigSubpanels}[6][0]{ 
     \expandafter\newcommand\csname#2\endcsname{ 
      \begin{figure}[htbp]
        \foreach [count=\i] \x in #6{%
            \labelphantom{fig:#2:\AlphAlph{\i}}
        }
        \centering
        \includegraphics[width=#4\linewidth,angle=#1]{#3}
        \caption{\textbf{\color{sectioncolor}\normalsize #5}}\label{fig:#2}
        \footnotesize
        \justifying
        \foreach [count=\i] \x in #6{%
            \noindent\subref*{fig:#2:\AlphAlph{\i}}~\x\space\\ 
        }
      \end{figure}
    }
}

\newcommand{\generateFig}[6][0]{ 
     \expandafter\newcommand\csname#2\endcsname{
      \begin{figure}[htbp]
        \centering
        \includegraphics[width=#4\linewidth,angle=#1]{#3}
        \caption{\textbf{\color{sectioncolor}\normalsize #5}\label{fig:#2}
        \footnotesize
        \normalfont
        #6
        }
        
      \end{figure}
    }
}

\newcommand{\generateSidewaysFigSubpanels}[6][0]{
     \expandafter\newcommand\csname#1\endcsname{ 
      \begin{figure}[htbp]
        \foreach [count=\i] \x in #5{%
            \labelphantom{fig:#2:\AlphAlph{\i}}
        }
        \centering
        \includegraphics[width=#3\linewidth,angle=#1]{#3}
        \caption{\textbf{\color{sectioncolor}\normalsize #5}}\label{fig:#2}
        \footnotesize
        \justifying
        \foreach [count=\i] \x in #6{%
            \noindent\subref*{fig:#2:\AlphAlph{\i}}~\x\space\\ 
        }
      \end{figure}
    }
}

\newcommand{\generateSidewaysFig}[6][0]{
     \expandafter\newcommand\csname#2\endcsname{ 
      \begin{sidewaysfigure}[htbp]
        \centering
        \includegraphics[width=#4\linewidth,angle=#1]{#3}
        \caption{\textbf{\color{sectioncolor}\normalsize #5}\label{fig:#2}
        \footnotesize
        \normalfont
        #6
        }
        
      \end{sidewaysfigure}
    }
}

\newcommand{\generateTab}[6][]{
     \expandafter\newcommand\csname#2\endcsname{ \begin{table}[ht]
          \centering
                \resizebox{#4\textwidth}{!}{
                \input{#3}
            }
            \caption{\textbf{\normalsize #5}\label{tab:#2}
            \footnotesize
            \normalfont
            #6
            }
            
        \end{table}
    }
}

\newcommand{\generateSidewaysTab}[6][]{
     \expandafter\newcommand\csname#2\endcsname{ \begin{sidewaystable}[ht]
          \centering
                \resizebox{#4\textwidth}{!}{
                \input{#3}
            }
            \caption{\textbf{\normalsize #5}\label{tab:#2}
            \footnotesize
            \normalfont
            #6
            }
            
        \end{sidewaystable}
    }
}

\usepackage[dvipsnames]{xcolor} 
\usepackage{changepage} 
\usepackage{enumitem} 

\usepackage{xurl}
\usepackage[
    backend=biber,
    citestyle=numeric-comp,
    bibstyle=authoryear,
    sorting=none,
    natbib=true,
    url=false,
    minbibnames=10,
    maxbibnames=10,
    uniquename=false,
    uniquelist=false,
    giveninits=true
]{biblatex}

\AtBeginBibliography{\setstretch{0.95}}
\let\cite\supercite

\defbibenvironment{bibliography}
  {\list
    {\printtext[labelnumberwidth]{%
       \printfield{labelprefix}%
       \printfield{labelnumber}}}
    {\setlength{\labelwidth}{\labelnumberwidth}%
     \setlength{\leftmargin}{\labelwidth}%
     \setlength{\labelsep}{\biblabelsep}%
     \addtolength{\leftmargin}{\labelsep}%
     \setlength{\itemsep}{\bibitemsep}%
     \setlength{\parsep}{\bibparsep}}%
     }
  {\endlist}
  {\item}

\DeclareFieldFormat{labelnumberwidth}{\mkbibbrackets{#1}}
\DeclareNameAlias{author}{family-given}

\AtEveryBibitem{\clearfield{month}}
\AtEveryBibitem{\clearfield{number}}
\AtEveryBibitem{\clearfield{issn}}

\DeclareFieldFormat[article]{title}{#1}

\DeclareFieldFormat{journaltitle}{#1\isdot}

\renewbibmacro{in:}{}

\renewbibmacro*{volume+number+eid}{%
  \printfield{volume}%
}
\DeclareFieldFormat[article]{volume}{\mkbibitalic{#1}}

\DeclareFieldFormat{doi}{\url{https://doi.org/#1}}

\DefineBibliographyStrings{english}{%
  page             = {},
  pages            = {},
}

\usepackage{xcolor}
\usepackage{caption}
\usepackage[table]{xcolor}
\definecolor{sectioncolor}{HTML}{9c4847}
\definecolor{black}{HTML}{000000}
\definecolor{linkcolor}{HTML}{008ebe}

\usepackage{titlesec}
\titleformat{\section}
{\color{sectioncolor}\normalfont\Large\bfseries}
{\thesection}{1em}{}

\titleformat{\subsection}
{\color{sectioncolor}\normalfont\large\bfseries}
{\thesubsection}{1em}{}

\DeclareCaptionFont{figuretitlecolor}{\color{sectioncolor}}
\DeclareCaptionFont{figurecaptioncolor}{\color{black}}
\DeclareCaptionFont{tabletitlecolor}{\color{sectioncolor}}
\DeclareCaptionFont{tablecaptioncolor}{\color{black}}
\hypersetup{
    colorlinks=true,
    linkcolor=linkcolor,
    urlcolor=linkcolor,
    citecolor=linkcolor
}

\makeatletter
\renewcommand\maketitle{\par
  \begingroup
    \flushleft
    \Large{\@title}\par
  \endgroup
  \vspace{0.5em}
  \begin{flushleft}
    \@author
  \end{flushleft}
}
\makeatother

\renewenvironment{abstract}{
  \begin{flushleft}
    \textbf{\abstractname}
  \end{flushleft}
  \vspace{-1.2em}
  \par
  \noindent\justify
  \parfillskip=0pt plus 1fil
}{
  \par
}

\title{\textbf{OPSDM: On-policy self-distillation for personalized agent memory via dual-perspective supervision}}

\author[1,2]{Shuochen Liu}
\author[1]{Na Luo}
\author[1]{Yuhao Chen}
\author[1]{Junda Lin}
\author[1,2]{Derong Xu}
\author[1]{Haotian Zhang}
\author[2,*]{Xiangyu Zhao}
\author[2]{Li Zeng}
\author[1,*]{Tong Xu}
\affil[1]{State Key Laboratory of Cognitive Intelligence, University of Science and Technology of China}
\affil[2]{City University of Hong Kong}
\affil[*]{Correspondence: \href{xy.zhao@cityu.edu.hk}{xy.zhao@cityu.edu.hk}, \href{tongxu@ustc.edu.cn}{tongxu@ustc.edu.cn}}

\date{}

\newcommand{\makeAbstract}{
\renewcommand{\abstractname}{\color{sectioncolor}ABSTRACT}
\begin{abstract}
\setlength{\parfillskip}{0pt plus 1fil}
\noindent 
Personalized agents are designed to support users over extended horizons by maintaining coherent memories of user preferences and behaviors that align with users' evolving goals. Existing learning-based approaches predominantly cast memory management as a long-horizon reinforcement learning (RL) problem driven by sparse terminal rewards. However, trajectory-level feedback suffers from severe temporal credit assignment across dozens of dialogue chunks, provides insufficient fine-grained operational guidance on whether to create or update entries, and incurs prohibitive query-time latency or off-policy state drift. We propose \textbf{\ourmodel}, a framework that reformulates long-horizon personalized memory construction into chunk-wise on-policy self-distillation with dense, token-level supervision. Since intermediate memory operations lack ground-truth labels, we design a dual-perspective privileged information constructor: \emph{forward consistency analysis} audits semantic overlaps against retrieved historical memories to arbitrate between targeted updates and new creations, while \emph{backward utility forecasting} anticipates future user queries to retain downstream-critical details. Synthesized via closed-loop draft verification, this guidance conditions a frozen privileged teacher to supervise the student's on-policy rollouts at the token level. Furthermore, to eliminate prefix covariate shift induced by evolving memory states, we introduce \emph{online student replay}, which dynamically reconstructs causal prefix memory banks under the current student policy. Experiments on the personalized memory benchmarks show that OPSDM outperforms retrieval-based methods and existing memory systems, thereby validating the effectiveness of on-policy self-distillation for agent memory.

\end{abstract}
}

\lstdefinestyle{prompt}{
    basicstyle=\ttfamily\fontsize{7pt}{8pt}\selectfont,
    frame=none,
    breaklines=true,
    backgroundcolor=\color{white},
    breakatwhitespace=true,
    breakindent=0pt,
    escapeinside={(*@}{@*)},
    numbers=none,
    numbersep=5pt,
    xleftmargin=5pt,
    aboveskip=2pt,
    belowskip=2pt,
}

\tcbset{
  aibox/.style={
    top=10pt,
    colback=white,
    enhanced,
    center,
  }
}

\newtcolorbox{AIbox}[2][]{aibox, title=#2,#1}

\colorlet{PBRedFrame}{red!60}
\colorlet{PBPurpleFrame}{purple!60}
\colorlet{PBOrangeFrame}{orange!60}
\colorlet{PBBlueFrame}{blue!50}

\tcbset{
  aiboxFrameOnly/.style={
    aibox,
    colback=white,
    colframe=black,
    boxrule=0.8pt,
    arc=2pt,
    left=6pt,
    right=6pt,
    top=6pt,
    bottom=6pt,
  }
}

\newtcolorbox{AIboxRedFrame}[2][]{aiboxFrameOnly, colframe=PBRedFrame, title=#2,#1}
\newtcolorbox{AIboxPurpleFrame}[2][]{aiboxFrameOnly, colframe=PBPurpleFrame, title=#2,#1}
\newtcolorbox{AIboxOrangeFrame}[2][]{aiboxFrameOnly, colframe=PBOrangeFrame, title=#2,#1}
\newtcolorbox{AIboxBlueFrame}[2][]{aiboxFrameOnly, colframe=PBBlueFrame, title=#2,#1}

\begin{document}

    \setstretch{1.15}


    \maketitle
    \makeAbstract
    \clearpage

    \section{INTRODUCTION}

The transition of large language models (LLMs)\cite{yang2025qwen3technicalreport, singh2026openaigpt5card} to long-running service agents\cite{hu2026memoryageaiagents, chen-etal-2024-recent, Xipeng} relies on the capability to perform persistent memory management. To sustain coherent, personalized interactions across multi-session dialogues\cite{zhang2024surveymemorymechanismlarge}, an agent must dynamically record and update evolving user preferences\cite{zheng2025lifelonglearninglargelanguage, wu2026knowmebenchbenchmarkingpersonunderstanding, jin-etal-2024-implicit, cheng-etal-2024-dialogues, chen2026dppmdualpathparametricmemory}, enabling consistent long-horizon task execution.
Along this line, early works adapted Retrieval-Augmented Generation (RAG)\cite{lewis2021retrievalaugmentedgenerationknowledgeintensivenlp, gao2024retrievalaugmentedgenerationlargelanguage, 3524938.3525306, karpukhin-etal-2020-dense, JMLR:v24:23-0037, 10.1145/3818621} by designing graph- and tree-based frameworks\cite{rezazadeh2025isolatedconversationshierarchicalschemas, chhikara2025mem0buildingproductionreadyai, sarthi2024raptorrecursiveabstractiveprocessing} to build structured, hierarchical memory architectures\cite{li2025camconstructivistviewagentic, xu2025singlemultigranularitylongtermmemory, xu2025amemagenticmemoryllm, wy_memotype}. More recently, approaches have formulated memory acquisition as a long-horizon Markov Decision Process (MDP)\cite{zhang2025surveyreinforcementlearninglarge}. Within these reinforcement learning (RL) frameworks~\cite{10766898, zhang2026landscapeagenticreinforcementlearning, wy_trajevolve}, memory operations are executed at each dialogue chunk, yet the policy is optimized primarily through a terminal reward obtained at the episode’s end\cite{wang2025memalphalearningmemoryconstruction}.
\begin{figure}[!htbp]
\centering
\includegraphics[width=0.95\columnwidth]{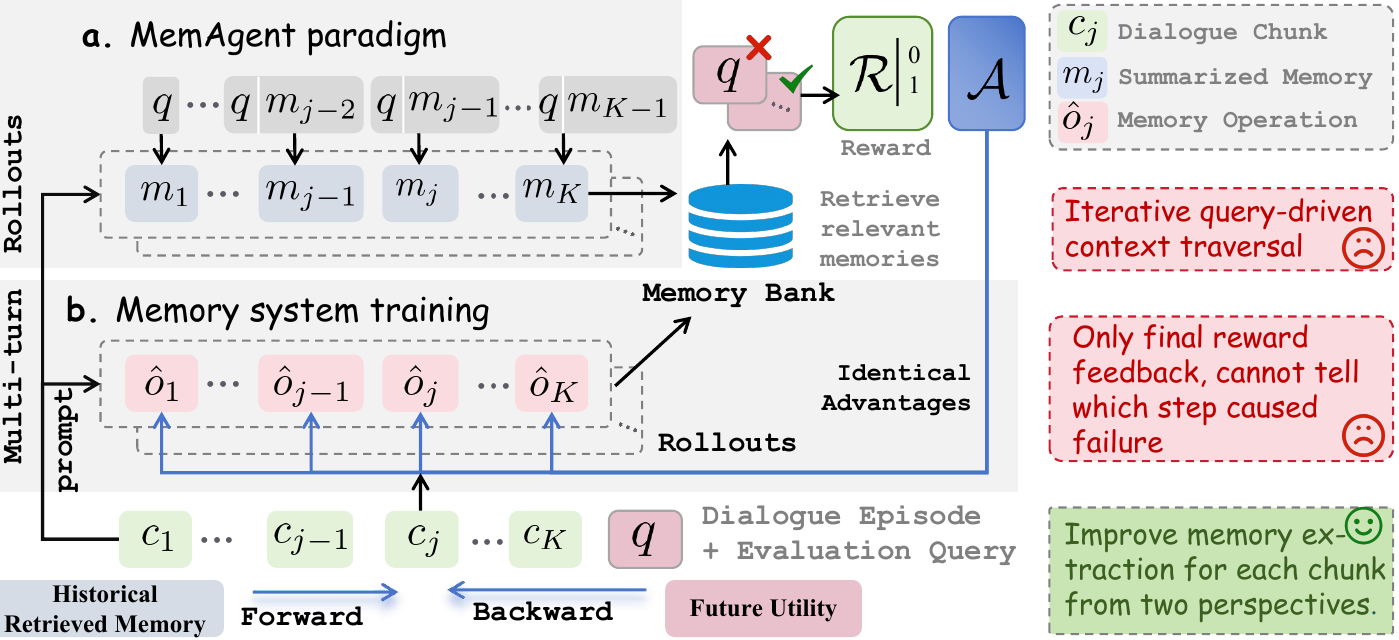}
\caption{Existing methods either require iterative query-based context traversal or rely on delayed rewards. OPSDM optimizes memory extraction for each dialogue chunk via on-policy self-distillation with dual-perspective information.}
\label{fig:intro}
\end{figure}
Although these advancements have pushed the boundaries of memory architectures and training pipelines, they remain constrained by three limitations: (1) As illustrated in Figure~\ref{fig:intro}, methods relying on scalar terminal rewards struggle to assign credit over extended horizons. When an agent fails to answer a downstream query, sparse trajectory-level feedback cannot distinguish whether the failure stems from an early missed extraction or an erroneous overwrite during later interactions\cite{ma2026finememfinegrainedfeedbackalignment}. (2) Even when memory operations are trainable, existing paradigms offer limited operation-level guidance. The policy must infer what to store, when to update, and how newly extracted information interacts with existing memory states, while repeatedly searching through massive contexts incurs computational overhead\cite{yu2025memagentreshapinglongcontextllm}. (3) This challenge is further exacerbated when agents process unbounded dialogues in discrete chunks. Passive chunking isolates the current segment from both historical memory consistency and future utility. Without a bidirectional perspective, agents produce memory operations that are locally plausible but globally conflicting, or insufficient to maintain a coherent user profile\cite{liu-etal-2024-lost, kang2026memreaderpassiveactiveextraction}.

To this end, we propose \textbf{OPSDM}, a framework that enhances personalized memory extraction within individual dialogue chunks by bridging historical context and future utility through dual-perspective privileged information. By converting long-horizon sparse rewards into dense, token-level supervision via an on-policy self-distillation (OPSD) paradigm\cite{zhao2026selfdistilledreasoneronpolicyselfdistillation}, OPSDM directly optimizes the quality of memory extraction for each intermediate chunk in extended dialogues. To overcome the lack of explicit, fine-grained operation-level guidance, we construct privileged information for the teacher model across two complementary perspectives. On the one hand, a \textbf{forward consistency analysis} grounds the current chunk against retrieved historical memories. It evaluates semantic overlaps to distinguish new entities from evolving preferences, prescribing precise operations (e.g., targeted \texttt{UPDATE}s versus new \texttt{CREATE}s) to prevent redundant or contradictory entries. On the other hand, a \textbf{backward utility forecasting} mechanism simulates downstream task validation. By forecasting future user queries that may stem from the current interaction, it evaluates whether the drafted memory retains high-fidelity preference facts for subsequent tasks. A \emph{closed-loop verification} mechanism then synthesizes these two perspectives to refine the student's draft as privileged teacher context, while \emph{online student replay} reconstructs preceding memory states with the latest student policy to mitigate mismatch from stale prefix states during training. Our contributions are summarized as follows:
\begin{itemize}[leftmargin=*, topsep=4pt, itemsep=0pt]
    \item We propose \ourmodel, which reformulates long-horizon memory management into a dense, token-level supervision framework with online student replay, effectively mitigating sparse-reward credit assignment and mitigating prefix state mismatch.
    \item We introduce a dual-perspective privileged information construction mechanism that unifies forward consistency analysis, backward utility forecasting, and closed-loop verification, providing fine-grained supervision for memory creation and updating.
    \item Extensive experiments on PersonaMem and PERMA demonstrate that \ourmodel outperforms retrieval-based methods, dedicated memory systems, and RL-based agents, while achieving strong average accuracy and substantially reducing memory retrieval latency and token overhead.
\end{itemize}

    \vspace{-5pt}
\section{RELATED WORK}
\vspace{-5pt}
\paragraph{Agent Memory.}
Endowing LLMs with persistent memory is crucial for executing long-horizon tasks across diverse domains\cite{zhang2024surveymemorymechanismlarge, luo2026storageexperiencesurveyevolution, chen2026vehiclemembenchexecutablebenchmarkmultiuser, kim2026traininglargelanguagemodels}, thereby laying the foundation for delivering personalized user services. To evaluate such personalized interaction capabilities, recent benchmarks\cite{jiang2025know, zhao2025llmsrecognizepreferencesevaluating, liu2026permabenchmarkingpersonalizedmemory, maharana2024evaluatinglongtermconversationalmemory, wu2025longmemevalbenchmarkingchatassistants, salemi-etal-2024-lamp} simulate long-horizon histories by embedding user preferences\cite{jiang2025personamemv2personalizedintelligencelearning,xu-etal-2026-learning, han2026learningsharepersonalizehierarchical, han2026personalizedmemoryrubricslearning} amidst irrelevant context. In response, early memory systems\cite{chhikara2025mem0buildingproductionreadyai, li2025memosmemoryosai, zhong2023memorybankenhancinglargelanguage, packer2024memgptllmsoperatingsystems} and lightweight lifelong frameworks such as LightMem~\cite{fang2025lightmemlightweightefficientmemoryaugmented} and SimpleMem~\cite{liu2026simplememefficientlifelongmemory} established foundational architectures for storing and retrieving user-specific information to facilitate long-term personalized companionship~\cite{zhang-etal-2018-personalizing}. Building upon these retrieval-augmented paradigms, subsequent research incorporated tailored reward mechanisms to enhance the model's ability to actively extract and manage key facts across contexts\cite{yu2025memagentreshapinglongcontextllm, zhang2026memskilllearningevolvingmemory, zhou2025simplestrongbaselinelongterm}. For instance, methods such as Mem-$\alpha$\cite{wang2025memalphalearningmemoryconstruction} and MemReader\cite{kang2026memreaderpassiveactiveextraction} employ reinforcement learning (RL) to train models to execute memory actions, drawing inspiration from ReAct\cite{yao2023reactsynergizingreasoningacting} to manage the memory bank. Concurrently, on the retrieval front, CoM\cite{xu2026chainofmemorylightweightmemoryconstruction} organizes retrieved memories into dynamically evolved reasoning chains with adaptive truncation, while NapMem\cite{xu2026passiveretrievalactivememory} navigates a linked, multi-granularity memory hierarchy as an action space rather than relying on passive, single-pass retrieval. However, despite these advancements in context scaling and active retrieval, on-policy distillation for fine-grained optimization of personalized memory construction and update remains underexplored. Many existing approaches either incur substantial retrieval costs when processing long dialogue histories or rely on additional reward supervision to optimize memory operations. In contrast, OPSDM diverges from both sparse RL-based extraction and long-context scaling. By leveraging token-level supervision, OPSDM synthesizes and verifies stable episodic facts to achieve precise memory extraction.

\paragraph{On-Policy Distillation.}
Traditional knowledge distillation~\cite{hinton2015distillingknowledgeneuralnetwork, kim-rush-2016-sequence, agarwal2024onpolicydistillationlanguagemodels, gu2026minillmonpolicydistillationlarge} relies on off-policy static datasets, which often introduce a distribution mismatch when the student model generates its own trajectories during inference\cite{fang2026knowledgedistillationdatasetdistillation}. On-Policy Distillation (OPD)\cite{song2026surveyonpolicydistillationlarge} mitigates this gap by sampling rollouts from the student's evolving policy and employing a teacher model to provide token-level feedback, offering a stable alternative to RL methods that suffer from sparse rewards and credit assignment bottlenecks\cite{li2026rethinkingonpolicydistillationlarge}. To reduce dependency on external teachers, recent advancements have introduced On-Policy Self-Distillation (OPSD)\cite{zhao2026selfdistilledreasoneronpolicyselfdistillation}, which instantiates both teacher and student roles from the same base model using asymmetric contexts: the teacher is conditioned on privileged information, whereas the student receives only standard inputs. Rather than utilizing ground-truth reasoning traces, OPHSD\cite{zhao2026trainingharnessesonpolicyharness} further generalizes this framework by incorporating a harness mechanism to synthesize richer privileged information for the teacher, thereby unlocking stronger supervision signals. MemOPD~\cite{liu2026memopdonpolicydistillationmemory} applies OPD to long-horizon agents by aligning teacher supervision with the original memory states of student rollouts. OPSDM extends OPHSD to agent memory and constructs the privileged information through a dual-perspective mechanism. By incorporating forward consistency analysis and backward utility forecasting into the teacher's condition, OPSDM delivers token-level supervision for each intermediate dialogue chunk without requiring ground-truth memory labels.
    
\section{MATERIALS AND METHODS}
\label{sec:method}

\begin{figure*}
\centering
\includegraphics[width=\linewidth]{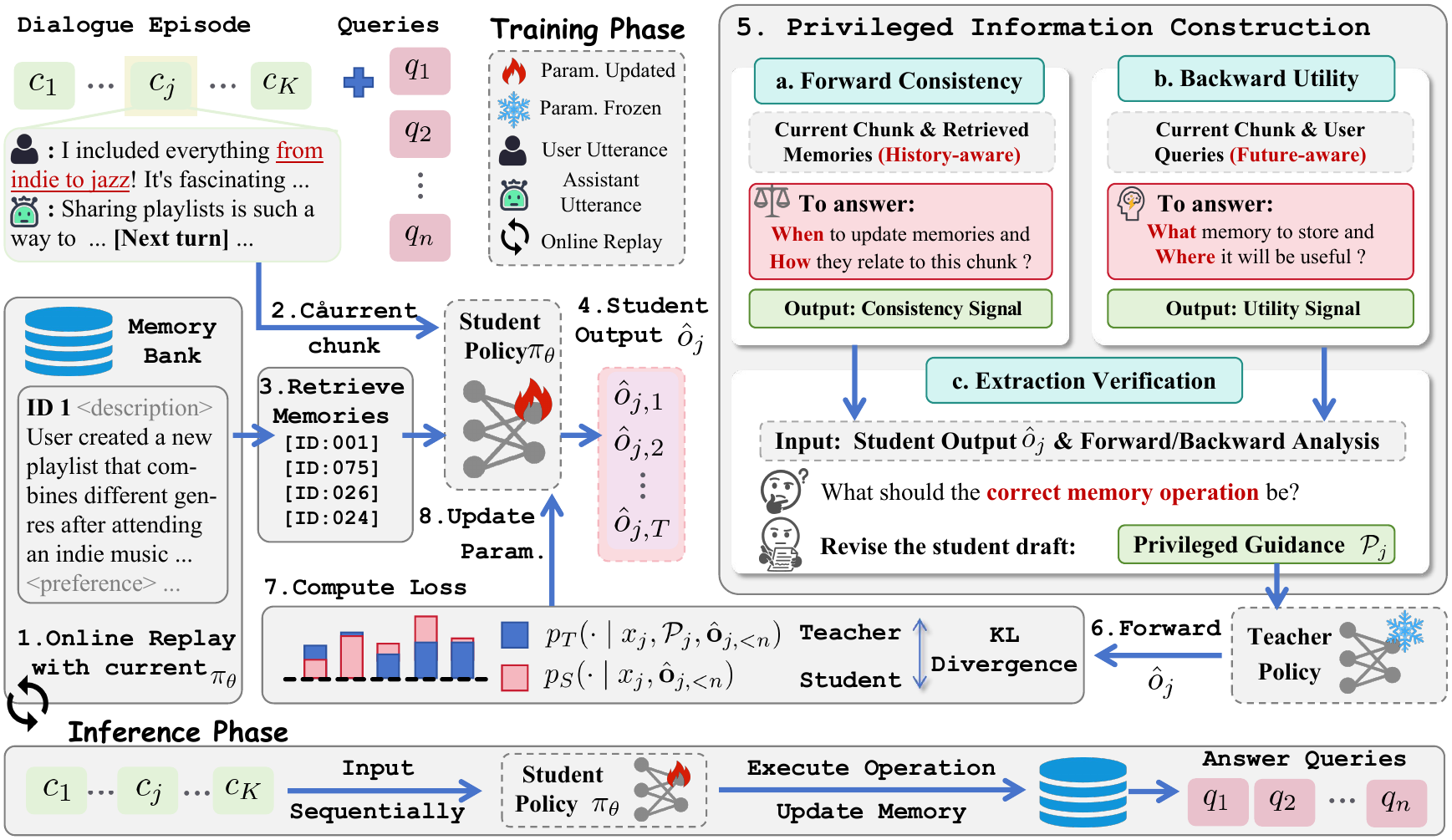}
\caption{Overview of OPSDM. The student generates operations based on the current dialogue chunk and retrieved memory. A constructor analyzes the draft from two perspectives and provides actionable guidance as privileged information. During training, online replay reconstructs the memory bank with the latest student policy to reconstruct prefix states using the current student policy.}
\label{fig:method}
\end{figure*}

In this section, we introduce the \ourmodel framework. Specifically, we first formulate the decomposition of long-horizon memory tasks and present the OPSD training paradigm as applied to each dialogue chunk. We then elaborate on the dual-perspective privileged information, detailing how forward-consistency analysis, backward utility forecasting, and extraction verification guide memory policy training, followed by our online student replay mechanism. The overall framework is illustrated in Figure~\ref{fig:method}.

\subsection{Task Definition}
Given a dialogue episode $e \in S$ between a user and an assistant, represented as a sequence of dialogue chunks $D_e = (c_1, \dots, c_K)$, the agent maintains an external memory bank $M$ ($M^{(0)} = \emptyset$). After processing the entire dialogue episode, the final memory state is evaluated using a question set $Q_e$. When processing chunk $c_j$, the agent predicts a sequence of structured memory operations $\hat{o}_j$ (e.g., \texttt{CREATE} or \texttt{UPDATE}) for chunk $c_j$, updating the memory bank as:
\begin{equation}
    M^{(j)} = \mathcal{T}\!\left(M^{(j-1)}, \hat{o}_j\right),
    \label{eq:task_transition}
\end{equation}
where $\mathcal{T}$ denotes the memory transition function. Once the episode concludes, the terminal state $M^{(K)}$ is queried to retrieve relevant entries and answer downstream questions in $Q_e$.

\subsection{Chunk-wise On-Policy Self-Distillation}
We decompose long-horizon memory management into a sequence of chunk-wise on-policy self-distillation (OPSD) processes, where the memory operation policy for each dialogue chunk is optimized through dense, token-level supervision rather than sparse terminal rewards. For each dialogue chunk $c_j$, the student policy $p_S$ first samples an on-policy memory operation sequence autoregressively:
\begin{equation}
    \hat{o}_j \sim p_S(\cdot \mid x_j),
    \label{eq:student_rollout}
\end{equation}
where $x_j = (c_j, M_{\text{ret}}^{(j-1)})$ denotes the student input consisting of the current chunk and the top-$k$ memories retrieved from $M^{(j-1)}$. The teacher policy $p_T$ evaluates token-level distributions along the exact same sampled operation sequence $\hat{o}_j$. While the student is conditioned solely on $x_j$, the teacher additionally receives privileged information $P_j$ during training. The student policy is optimized by minimizing the token-level forward KL divergence along the on-policy trajectory:
\begin{equation}
    \mathcal{L} = \mathbb{E}_{e \sim S}\, \mathbb{E}_{\hat{o}_j \sim p_S(\cdot \mid x_j)} \left[ \frac{1}{|\hat{o}_j|} \sum_{n=1}^{|\hat{o}_j|} D_{\text{KL}}\!\left( p_T(\cdot \mid x_j, P_j, \hat{o}_{j,<n}) \;\|\; p_S(\cdot \mid x_j, \hat{o}_{j,<n}) \right) \right],
    \label{eq:base_kl}
\end{equation}
where $\mathcal{S}$ denotes the training set of dialogue episodes. $D_{\text{KL}}(\cdot \| \cdot)$ denotes the token-level KL divergence. Crucially, the effectiveness of Equation~\eqref{eq:base_kl} hinges on how the privileged information $P_j$ is constructed to supply corrective signals unavailable to the student during standard rollout.

\begin{figure*}[!t]
\centering
\includegraphics[width=\linewidth]{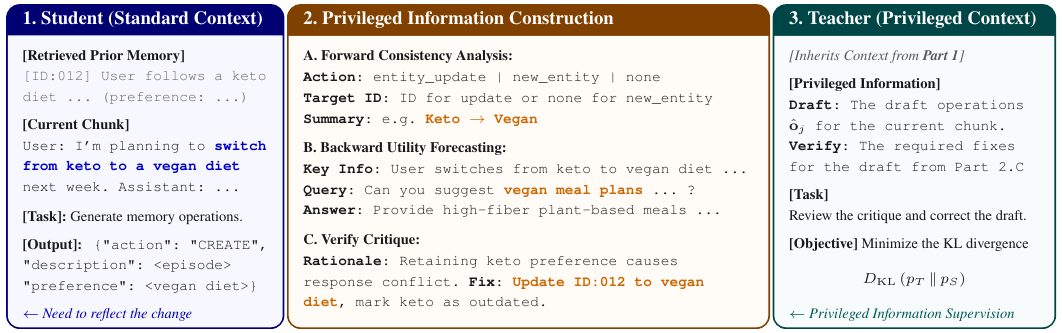}
\caption{Three-stage prompt formulation of OPSDM. (1) The student observes only the retrieved memory and current dialogue chunk to generate an on-policy draft operation. (2) A privileged information constructor performs forward consistency, backward utility, and extraction verification to produce guidance. (3) The teacher conditions on both the student's draft and the privileged information to perform a forward pass over the student draft, producing token distributions for token-level KL supervision.}
\label{fig:prompt_design}
\end{figure*}

\subsection{Privileged Information Construction}
OPSD~\cite{zhao2026selfdistilledreasoneronpolicyselfdistillation} 
introduces an information asymmetry between the trainable student $p_S$ (parameterized as $\pi_\theta$) and the frozen teacher $p_T$ (parameterized as $\pi_{\theta_0}$), where both policies are initialized from identical backbone weights $\theta_0$ while only the teacher accesses privileged context. To enable effective personalization learning without ground-truth memory labels, we construct privileged information $P_j$ for each chunk $c_j$ through a constructor module $\mathcal{H}$, comprising two analyses and a closed-loop verification stage:
\begin{equation}
    P_j = \mathcal{H}\!\left(c_j, M_{\text{ret}}^{(j-1)}, \hat{o}_j\right) = \mathcal{H}_{\text{ver}}\!\left(\mathcal{H}_{\text{fwd}}(\cdot),\, \mathcal{H}_{\text{bwd}}(\cdot),\, \hat{o}_j\right),
    \label{eq:pi_module}
\end{equation}
where forward consistency $\mathcal{H}_{\text{fwd}}$ audits compatibility with historical memories, backward utility forecasting $\mathcal{H}_{\text{bwd}}$ anticipates the future task utility of candidate facts, and draft verification $\mathcal{H}_{\text{ver}}$ synthesizes both analyses against the student-generated draft $\hat{o}_j$ to produce actionable supervision.

\paragraph{Forward Consistency Analysis.}
To mitigate memory inconsistencies such as duplicate records or stale preference retention arising from long-term accumulation~\cite{xiong-etal-2026-memory}, $\mathcal{H}_{\text{fwd}}$ compares the retrieved historical memory $M_{\text{ret}}^{(j-1)}$ against the current dialogue chunk $c_j$ to infer the required state transitions. As illustrated in Figure~\ref{fig:prompt_design} and Supplementary Information, a privileged information (PI) constructor $\mathcal{C}_H$ produces $N_j^f$ structured consistency cues that distinguish between introducing previously unseen information and modifying existing memory entries:
\begin{equation}
    h_j^{\text{fwd}} = \left\{(t_i, \eta_i, s_i)\right\}_{i=1}^{N_j^f} = \mathcal{H}_{\text{fwd}}\!\left(c_j, M_{\text{ret}}^{(j-1)}\right),
    \label{eq:fwd}
\end{equation}
where $t_i \in \{\texttt{new\_entity}, \texttt{entity\_update}, \texttt{none}\}$ denotes the finding type, $\eta_i$ specifies the target memory ID to be updated (or empty for \texttt{new\_entity}), and $s_i$ provides a concise rationale. This history-aware signal anchors memory edits to the existing bank structure.

\paragraph{Backward Utility Forecasting.}
While forward consistency determines \emph{how} memory should be updated, it does not indicate \emph{what} fine-grained details will prove valuable in future interactions~\cite{zhang2026memrlselfevolvingagentsruntime}. 
Consequently, memory policies optimized solely for local consistency may omit subtle attributes required by downstream tasks. Prior to training, for each dialogue episode $e$, $\mathcal{H}_{\text{bwd}}$ associates every query in $Q_e^{\text{train}}$ with the dialogue chunk containing its supporting evidence. For chunks without directly linked queries, we use existing query--answer pairs as in-context demonstrations~\cite{brown2020languagemodelsfewshotlearners} 
to synthesize $N_j^b$ plausible future user queries $\tilde{q}_i$ together with their chunk-grounded answers $\tilde{a}_i$ via $\mathcal{C}_H$:
\begin{equation}
    h_j^{\text{bwd}} = \mathcal{H}_{\text{bwd}}\!\left(c_j, M_{\text{ret}}^{(j-1)}, Q_e^{\text{train}}\right) = \left\{(\tilde{q}_i, \tilde{a}_i)\right\}_{i=1}^{N_j^b}.
    \label{eq:bwd}
\end{equation}
As a result, $h_j^{\text{bwd}}$ steers chunk-level memory extraction toward anticipated conversational needs, aligning stored representations with downstream evaluation objectives.
All query associations and in-context demonstrations are derived exclusively from the training split, without accessing evaluation queries.





\paragraph{Extraction Verification.}
Integrating the consistency cues from forward analysis and the utility targets from backward forecasting, $\mathcal{H}_{\text{ver}}$ critiques the student's on-policy draft $\hat{o}_j$ to close the verification loop:
\begin{equation}
    h_j^{\text{ver}} = (r_j, \kappa_j) = \mathcal{H}_{\text{ver}}\!\left(\hat{o}_j, h_j^{\text{fwd}}, h_j^{\text{bwd}}\right),
    \label{eq:ver}
\end{equation}
where $r_j$ denotes diagnostic critique feedback on $\hat{o}_j$ and $\kappa_j$ specifies concrete, minimal revision instructions. 
Conditioning the teacher on the student's draft $\hat{o}_j$ and the verification signal $h_j^{\text{ver}}$ anchors teacher supervision to the sampled operation sequence while emphasizing the corrections identified by the verification process.



\subsection{Online Replay and Optimization Objective}
\label{sec:optimization}

\paragraph{Online Student Replay.}
Unlike stateless single-turn tasks, long-horizon memory training requires each chunk $c_j$ to be conditioned on retrieved entries $M_{\text{ret}}^{(j-1)}$ drawn from the bank accumulated over all preceding chunks. If $M_{\text{ret}}^{(j-1)}$ is pre-computed offline using the initial policy $\pi_{\theta_0}$, updating $\theta$ induces a growing state distribution mismatch~\cite{zhu2026facesonpolicydistillationpitfalls}: 
the student is optimized on stale retrieval contexts whose granularity and phrasing diverge from the memory banks it will actually construct at inference time.
To mitigate prefix state mismatch by reconstructing memory banks under the current student policy, we introduce \emph{online student replay}. Rather than relying on static pre-materialized memory traces, we synchronize the latest student parameters $\theta$ to an inference worker after each optimization step and reconstruct the prefix memory bank online before optimizing chunk $c_j$:
\begin{equation}
    M^{(j-1)} = \text{Replay}\!\left(\pi_\theta, D_{e,<j}\right),
    \label{eq:replay_high}
\end{equation}
where $\pi_\theta$ denotes the current student policy and $D_{e,<j} = (c_1, \dots, c_{j-1})$ represents all preceding chunks in episode $e$. Concretely, starting from $M^{(0)} = \emptyset$, the replay engine sequentially rolls out greedy operations without gradient tracking across $i = 1, \dots, j-1$:
\begin{equation}
    \tilde{o}_i = \arg\max_{o}\, \pi_\theta\!\left(o \;\middle|\; c_i,\, \text{Retrieve}(M^{(i-1)}, c_i)\right), \qquad M^{(i)} = \mathcal{T}\!\left(M^{(i-1)}, \tilde{o}_i\right).
    \label{eq:replay_step}
\end{equation}

Retrieval is performed over the reconstructed bank $M^{(j-1)}$ to obtain $M_{\text{ret}}^{(j-1)}$ for chunk $c_j$. Using prefix replay bounds the per-step memory cost to a single training chunk while allowing memory bank construction and policy optimization to co-evolve throughout training.
\paragraph{Optimization Objective and Inference.}
In \ourmodel, the privileged information $P_j$ is instantiated via extraction verification $h_j^{\text{ver}}$ (paired with the draft reference), so that the frozen teacher $\pi_{\theta_0}$ predicts token distributions as:
\begin{equation}
    p_T\Bigg(\cdot \;\Bigg|\; x_j,\, \underbrace{h_j^{\text{ver}}}_{P_j},\, \hat{o}_{j,<n}\Bigg).
    \label{eq:teacher_cond}
\end{equation}

To prevent outlier logit spikes on structural tokens from dominating updates and to avoid over-optimizing sequence termination, we apply token-level KL clipping with threshold $\tau$ and mask the end-of-sequence (\texttt{<EOS>}) token in Equation~\eqref{eq:base_kl}, yielding the practical training objective:

\begin{equation}
\begin{aligned}
\mathcal{L}_{\text{clip}}(\theta)
&= \mathbb{E}_{e \sim S}\,
   \mathbb{E}_{\hat{o}_j \sim \pi_\theta(\cdot \mid x_j)}
   \Bigg[
   \frac{1}{\sum_{n=1}^{|\hat{o}_j|}\mathbb{I}_n}
   \sum_{n=1}^{|\hat{o}_j|}
   \mathbb{I}_n \cdot
\\
&\qquad
   \min\!\Bigg(
   D_{\text{KL}}\!\left(
   p_T(\cdot \mid x_j, h_j^{\text{ver}}, \hat{o}_{j,<n})
   \,\|\, 
   \pi_\theta(\cdot \mid x_j, \hat{o}_{j,<n})
   \right),
   \tau
   \Bigg)
   \Bigg],
\end{aligned}
\label{eq:clipped_kl}
\end{equation}
where $\mathbb{I}_n = \mathbb{I}[\hat{o}_{j,n} \neq \texttt{<EOS>}]$. During inference, the constructor $\mathcal{C}_H$, teacher $p_T$, and replay engine are removed; the trained student policy $\pi_\theta$ executes memory operations in a single pass using only the standard context $x_j$ to serve $Q_e^{\text{eval}}$, incurring zero additional test-time overhead while retaining the consistency- and utility-aware behaviors distilled during training.

\section{RESULTS AND DISCUSSION}

\subsection{Experiment Setup}

\paragraph{Datasets and Metrics}

We evaluate \ourmodel on two long-horizon personalized memory benchmarks: \textbf{PersonaMem}\cite{jiang2025know} and \textbf{PERMA}\cite{liu2026permabenchmarkingpersonalizedmemory}. PersonaMem assesses user profiling across seven query categories at 32K  and 128K context lengths. PERMA evaluates personalized memory retrieval and reasoning across four splits spanning clean (\texttt{C}) vs.\ noisy (\texttt{N}) histories and single-domain (\texttt{Single}) vs.\ multi-domain (\texttt{Multi}) tasks. All datasets are partitioned into disjoint training and test sets by user persona, guaranteeing zero persona or episode leakage. Dialogue histories are segmented into 2,048-token chunks. Following standard protocol, we report exact multiple-choice accuracy (\%) on each split, the macro-average accuracy across benchmarks, and the average number of retrieved memory tokens per query (\texttt{\# Token}). Dataset statistics are detailed in Supplementary Information.

\paragraph{Baselines}

We benchmark \ourmodel against several methods: \textbf{LongContext} injects dialogue histories into the context window, while \textbf{RAG} adopts a standard paradigm to retrieve relevant dialogue turns via semantic similarity. We include retrieval-enhanced approaches, such as \textbf{CAM}\cite{li2025camconstructivistviewagentic} and \textbf{CoM}\cite{xu2026chainofmemorylightweightmemoryconstruction}, which improve retrieval quality by incorporating organizational strategies, as well as graph-based personalized PageRank retrieval (\textbf{HippoRAG2}~\cite{pmlr-v267-gutierrez25a}). Beyond retrieval-based methods, we compare against dedicated memory systems, such as \textbf{LightMem}\cite{fang2025lightmemlightweightefficientmemoryaugmented} and \textbf{SimpleMem}\cite{liu2026simplememefficientlifelongmemory}, which maintain and organize memory structures throughout interactions. Finally, we evaluate against RL-based memory agents, including \textbf{MemAgent}\cite{yu2025memagentreshapinglongcontextllm}, \textbf{Mem-$\alpha$}\cite{wang2025memalphalearningmemoryconstruction}, \textbf{MemReader}~\cite{kang2026memreaderpassiveactiveextraction} and \textbf{MemRL}\cite{zhang2026memrlselfevolvingagentsruntime}, which optimize memory strategies through feedback.


\paragraph{Implementation Details}


For fair comparison, all memory-based methods use \texttt{Qwen3-4B}~\cite{yang2025qwen3technicalreport} as the memory writer, \texttt{BGE-M3}~\cite{bge_m3} as the frozen dense embedder, and \texttt{Qwen2.5-7B-Instruct} as the frozen downstream answer model~\cite{yu2025memagentreshapinglongcontextllm}. In \ourmodel, both student $\pi_\theta$ and frozen teacher $\pi_{\theta_0}$ are initialized from \texttt{Qwen3-4B} with thinking mode disabled (\texttt{enable\_thinking=False}), ensuring aligned output formatting without reasoning-token overhead; \texttt{Qwen3-14B} serves exclusively during training as the privileged information constructor $\mathcal{C}_H$. Student rollouts use temperature $0.7$, KL clipping $\tau = 5.0$, batch size $8$, and cosine learning rate $10^{-6}$ for $1$ epoch. After each optimization step, updated student weights are exported to a dedicated \texttt{vLLM}~\cite{10.1145/3600006.3613165} worker to execute online student replay. During both chunk-level write retrieval and final question answering, we retrieve up to top-$10$ structured entries with a cosine similarity threshold of $0.3$ across all splits. All evaluations use deterministic greedy decoding (\texttt{temperature=0}). Full hyperparameters are provided in Supplementary Information.

\begin{table*}[!t]
\centering
\small
\setlength{\tabcolsep}{4pt}
\renewcommand{\arraystretch}{1.15}

\begin{tabular*}{\textwidth}{@{\extracolsep{\fill}}lcccccc|cc}
\toprule
\multirow{2}{*}{\textbf{Method}} &
\multicolumn{2}{c}{\textbf{PersonaMem}} &
\multicolumn{4}{c}{\textbf{PERMA}} &
\multicolumn{2}{c}{\textbf{Average}} \\
\cmidrule(lr){2-3}
\cmidrule(lr){4-7}
\cmidrule(lr){8-9}
& 32K & 128K &
C-Single & C-Multi & N-Single & N-Multi &
Accuracy & \# Token $\downarrow$ \\
\midrule
\rowcolor{gray!15}
\multicolumn{9}{c}{\textbf{Base Model and RAG-Enhanced Methods}} \\
\addlinespace[2pt]

Long Context & 44.00 & 38.00 & 35.19 & 33.33 & 32.10 & 29.82 & 36.81 & 10000.0 \\
RAG & 45.33 & 38.00 & 46.91 & 33.33 & 45.68 & \underline{35.09} & 40.96 & 6734.5 \\
CAM & 40.00 & 31.33 & 35.80 & 31.58 & 35.80 & 29.82 & 34.46 & 7650.1 \\
CoM & 46.22 & 34.00 & 40.74 & 28.07 & 40.12 & 33.33 & 37.84 & 20760.1 \\
HippoRAG2 & 43.11 & 37.33 & 40.12 & 31.58 & 41.36 & 33.33 & 38.41 & 1746.7 \\

\midrule
\rowcolor{gray!15}
\multicolumn{9}{c}{\textbf{Memory Systems}} \\
\addlinespace[2pt]

SimpleMem & \underline{47.11} & \underline{46.00} & \underline{48.77} & 29.82 & 44.44 & 33.33 & 42.82 & \underline{566.9} \\
LightMem & 44.89 & 31.33 & 48.15 & 35.09 & \textbf{50.62} & 33.33 & 39.95 & 735.8 \\

\midrule
\rowcolor{gray!15}
\multicolumn{9}{c}{\textbf{RL-based Methods}} \\
\addlinespace[2pt]

MemAgent & 46.22 & 45.33 & 47.53 & 31.58 & 48.15 & 33.33 & \underline{42.96} & 988.8 \\
Mem-$\alpha$ & 44.89 & 38.67 & 40.74 & \underline{40.35} & 40.74 & 31.58 & 40.06 & 1407.4 \\
MemRL & 45.33 & 38.00 & 45.06 & 31.58 & 47.53 & 29.82 & 40.08 & 9926.9 \\
MemReader & 46.67 & 43.33 & 43.21 & 35.09 & 44.44 & \underline{35.09} & 42.23 & 911.0 \\

\midrule
\textbf{\ourmodel(Ours)} &
\textbf{49.33} &
\textbf{48.67} &
\textbf{51.23} &
\textbf{42.11} &
\underline{49.38} &
\textbf{38.60} &
\textbf{47.17} &
\textbf{545.8} \\

\bottomrule
\end{tabular*}

\caption{Comparison across baselines. We report results on PersonaMem (32K/128K) and PERMA under various settings. For PERMA, C/N denote clean/noisy context; suffixes indicate single-/multi-domain queries. \# Token is the number of tokens used for retrieved information in evaluation. Bold marks optimal performance; underlines denote the second-best results.}
\label{tab:overall_eval2}

\end{table*}

\subsection{Main Results}

\paragraph{Effectiveness of Memory Operation Optimization}

To evaluate the effectiveness of OPSDM in memory management, we compare it with three categories of baselines. As shown in Table~\ref{tab:overall_eval2}, RAG improves performance by retrieving relevant historical dialogues, alleviating information loss from limited context windows (36.81\%$\rightarrow$40.96\%). Although CAM achieves effective information compression for documents, its performance is limited in dialogue-based personalization scenarios (34.46\%). CoM organizes raw dialogues through chain construction, which helps summarize historical events. However, without profile modeling, the memories may introduce additional reasoning burdens for downstream tasks. While memory systems for personalized agents achieve superior performance, they typically rely on dedicated memory management pipelines, which introduce additional system complexity. OPSDM achieves the best performance, reaching an accuracy of \textbf{47.17\%} while consuming the fewest retrieved tokens (\textbf{545.8}), suggesting that effective long-term personalized memory requires more than simply improving retrieval or storage and highlighting the importance of optimizing each memory operation.

\paragraph{On-policy Supervision Mitigates RL Optimization Challenges}

Compared with RL-based methods, OPSDM surpasses MemAgent, MemReader, Mem-$\alpha$, and MemRL by 4.21, 4.94, 7.11, and 7.09 percentage points (pp), respectively, while reducing retrieved token footprints by $40\%$--$94\%$. Although MemAgent also employs RL to optimize memory updates, it processes long inputs sequentially and maintains a fixed-length memory through an overwrite strategy. Its original design targets long-context questions rather than modeling evolving user profiles. While MemAgent remains competitive on single-domain splits via exhaustive query-time context scanning, its lack of persistent preference consolidation limits multi-domain generalization ($31.58\%$ on \texttt{C-Multi}). Methods trained with sparse or LLM-judged RL rewards (Mem-$\alpha$, MemReader) suffer from noisy credit assignment across dozens of chunks, particularly on 128K contexts ($38.00\%$--$45.33\%$ vs.\ \textbf{48.67\%} for \ourmodel). Converting sparse terminal feedback into chunk-wise, dual-perspective token-level supervision enables reliable preference updates.


\begin{figure}[!t]
\centering
\includegraphics[width=0.47\columnwidth]{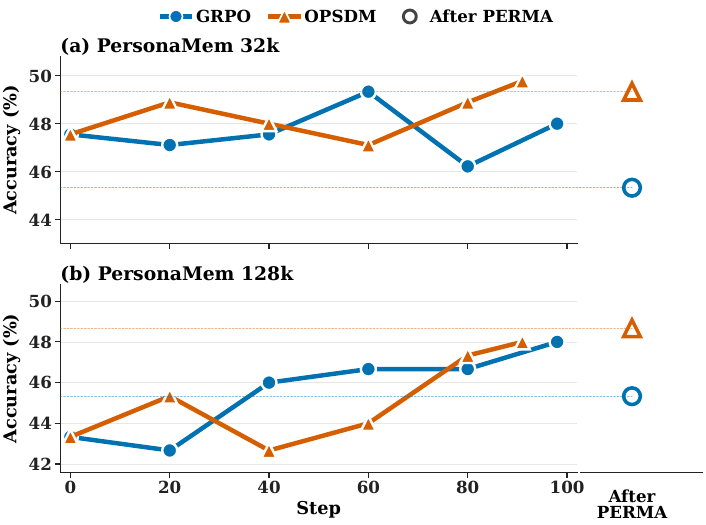}
\hfill
\includegraphics[width=0.51\columnwidth]{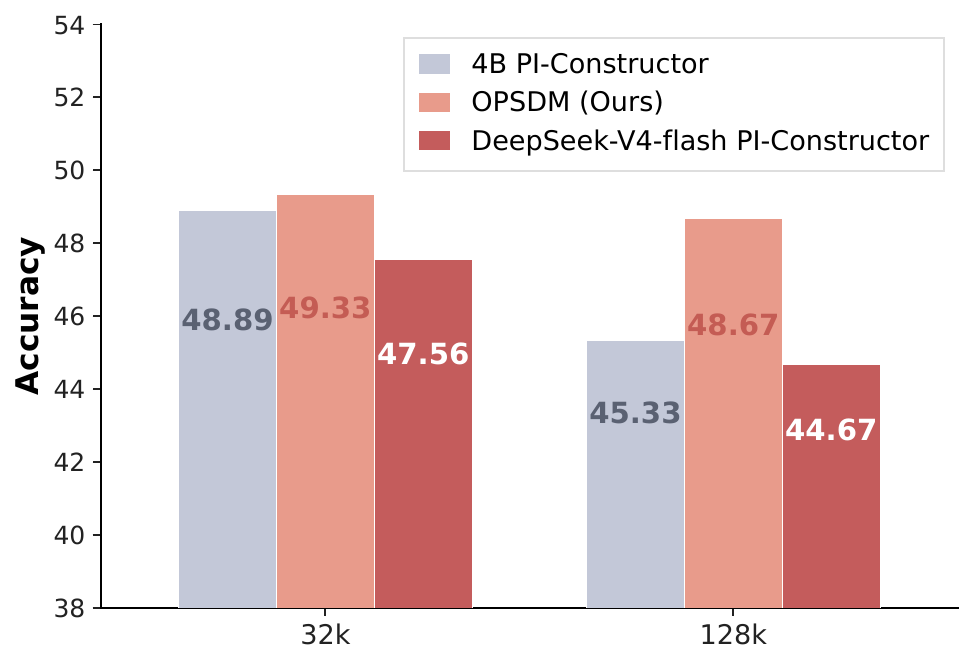}
\caption{(a) Evaluation accuracy of recurrent GRPO and \ourmodel on PersonaMem 32K and 128K. Solid lines trace training from the shared initialization at step 0 to step 98 (GRPO) and step 91 (\ourmodel); open markers denote accuracy after the subsequent PERMA adaptation. (b) Accuracy under different privileged-information (PI) constructor backbones: \texttt{Qwen3-4B}, \texttt{Qwen3-14B}, and \texttt{DeepSeek-V4-flash}.}
\label{fig:training_ablation}

\end{figure}

\subsection{Optimization Granularity and Training Paradigm Analysis}


To isolate the effect of the training algorithm from prompt and schema design, Table~\ref{tab:overall_eval3} compares five paradigms under the same structured memory prompt and backbone: untrained \textbf{Base}, one-shot in-context learning (\textbf{ICL}), offline supervised fine-tuning (\textbf{SFT}), episode-level multi-turn \textbf{GRPO} with terminal QA accuracy rewards, and \textbf{\ourmodel}. All five paradigms use a frozen \texttt{Qwen2.5-7B-Instruct} answerer to evaluate the resulting memory. ICL, SFT, and episode-level GRPO differ in how the 4B memory writer is supervised. Specifically, ICL retains the writer's pretrained parameters and incorporates a single demonstration into the chunk-level prompt. SFT uses a frozen \texttt{Qwen3-14B} to perform forward consistency, backward utility, and extraction verification, after which a frozen \texttt{Qwen3-4B} teacher generates memory-operation traces conditioned on the resulting privileged prefix. The 4B writer is then trained through offline next-token prediction on the corresponding student prompts. Episode-level GRPO also updates only the memory writer, treating each long context as an episode: the writer sequentially commits chunk-level memory operations, after which the frozen answerer retrieves and uses the resulting memory bank to answer the terminal MCQ. The accuracy serves as the group-relative reward for the entire trajectory. 


\paragraph{Limitations of Prompting and Offline SFT.}

Adding one-shot exemplars (ICL) improves \texttt{C-Multi} ($36.84\% \rightarrow 42.11\%$) and \texttt{C-Single} ($46.30\% \rightarrow 46.91\%$). It degrades 128K performance ($43.33\% \rightarrow 38.67\%$) and lowers overall accuracy ($42.69\%$ vs.\ $44.10\%$), as static exemplars over-constrain extraction across diverse topics. Offline SFT ($101$ steps: $91$ on PersonaMem + $10$ on PERMA) trains on memory-operation traces produced with the same pipeline and frozen 4B teacher as \ourmodel. Imitating these traces yields the best 128K score in the table ($50.67\%$, $+7.34$ over Base) and only a mild 32K regression ($47.56\% \rightarrow 46.22\%$), suggesting that teacher operations densify long-context extraction relative to the untrained writer. The same clones do not transfer to PERMA: \texttt{C-Single} is unchanged ($46.30\%$), while both multi-hop splits fall to $33.33\%$, for $43.98\%$ overall.

\paragraph{Chunk-Wise Token Supervision vs.\ Episode-Level GRPO.}
In multi-turn GRPO, the 4B writer processes all chunks in an episode and receives a terminal scalar reward from the 7B answerer over $\mathcal{Q}_e$. As shown in Table~\ref{tab:overall_eval3} and Figure~\ref{fig:training_ablation}(a), \ourmodel outperforms GRPO ($47.17\%$ vs.\ $43.23\%$ overall, $+3.94$ pp). Tracing checkpoint trajectories in Figure~\ref{fig:training_ablation}(a) reveals two key dynamics: (1) During PersonaMem training, GRPO oscillates on 32K (peaking at $49.33\%$ at step 60 before dropping to $46.22\%$ at step 80 and $48.00\%$ at step 98), whereas \ourmodel climbs steadily to $49.78\%$ on 32K and $48.00\%$ on 128K at step 91. (2) During PERMA adaptation (dashed segments), episode-level GRPO suffers severe cross-domain forgetting on PersonaMem, dropping from $48.00\%$ to $45.33\%$ on both 32K and 128K; conversely, \ourmodel preserves 32K accuracy ($49.33\%$) and further improves 128K accuracy to 48.67\%, confirming that localized KL supervision stabilizes continual domain adaptation.




\begin{table*}[t]
\centering
\setlength{\tabcolsep}{6.5pt}
\begin{tabular}{l|c|cc|cccc|c}
\toprule
\multirow{2}{*}{\textbf{Method}} & 
\multirow{2}{*}{\makecell{\textbf{Training}\\\textbf{Steps}}} &
\multicolumn{2}{c|}{\textbf{PersonaMem}} & 
\multicolumn{4}{c|}{\textbf{PERMA}} & \\
& & 32K & 128K & C-Single & C-Multi & N-Single & N-Multi & 
\multirow{-2}{*}{\textbf{Avg.}} \\ 
\midrule
Base  & - & \underline{47.56} & 43.33 & 46.30 & \underline{36.84} & \underline{47.53} & \textbf{40.35} & \underline{44.10} \\
ICL   & - & \underline{47.56} & 38.67 & \underline{46.91} & \textbf{42.11} & 43.21 & 36.84 & 42.69 \\
SFT   & 101 & 46.22 & \textbf{50.67} & {46.30} & 33.33 & 45.06 & 33.33 & 43.98 \\
GRPO  & 101 & 45.33 & 45.33 & 45.68 & 35.09 & 46.91 & 36.84 & 43.23 \\
\textbf{\ourmodel} & 101 & \textbf{49.33} & \underline{48.67} & \textbf{51.23} & \textbf{42.11} & \textbf{49.38} & \underline{38.60} & \textbf{47.17} \\
\bottomrule
\end{tabular}
\caption{Performance comparison across optimization granularities. Base denotes the untrained baseline. ICL uses a one-shot exemplar for chunk-level memory operations, whereas GRPO applies multi-turn RL with terminal accuracy rewards.}
\label{tab:overall_eval3}
\end{table*}

\begin{wraptable}[17]{r}[0pt]{0.42\columnwidth}
\vspace{-10pt}
\centering
\small
\begingroup 
\color{black} 
\setlength{\tabcolsep}{3pt}
\renewcommand{\arraystretch}{1.2}
\begin{tabular}{l|cc|cc}
\toprule
\multirow{2}{*}{\textbf{Setting}} & \multicolumn{2}{c|}{\textbf{PersonaMem}} & \multicolumn{2}{c}{\textbf{PERMA}} \\
 & 32K & 128K & C-S & N-S \\
\midrule
Base & 47.56 & 43.33 & 46.30 & 47.53 \\
\textbf{OPSDM} & \textbf{49.33} & \underline{48.67} & \textbf{51.23} & \underline{49.38} \\
\emph{w/o} FC & 47.11 & \textbf{49.33} & 48.77 & 45.68 \\
\emph{w/o} BU & 47.11 & 43.33 & 48.15 & 47.53 \\
\emph{w/o} OR & \underline{48.00} & 44.00 & 47.53 & 46.91 \\
\emph{w/} tthink & 46.67 & 46.00 & \underline{49.38} & \textbf{50.00} \\
\midrule
\rowcolor[gray]{0.9} + GRPO* & 56.00 & 56.00 & 55.56 & 53.70 \\
\bottomrule
\end{tabular}
\caption{Ablation studies over three components. FC, BU, and OR denote Forward Consistency, Backward Utility, and Online Replay, respectively. The + GRPO* row freezes the trained 4B \ourmodel{} writer, materializes memory banks offline, and applies GRPO only to the answer model.}
\label{tab:ablation}
\endgroup 
\vspace{-6pt}
\end{wraptable}

\subsection{Ablation Study}


Table~\ref{tab:ablation} ablates the core components of \ourmodel across PersonaMem and single-domain PERMA splits.
\textbf{(1) Dual Perspective Supervision:} Removing Forward Consistency (\texttt{w/o FC}) drops 32K accuracy by $2.22$ ($49.33\% \rightarrow 47.11\%$) and degrades noisy-context robustness on \texttt{N-Single} by $3.70$ points ($49.38\% \rightarrow 45.68\%$), as unverified edits accumulate duplicate or conflicting entries under distractor turns. Removing Backward Utility (\texttt{w/o BU}) causes the steepest drop on 128K ($48.67\% \rightarrow 43.33\%$, reverting to the Base level) and reduces the average by $3.12$ points, confirming that anticipating future query utility is essential to retain task-critical details across ultra-long horizons.
\textbf{(2) Online Student Replay:} Disabling online replay (\texttt{w/o OR}, substituting static prefix banks) sharply degrades 128K ($48.67\% \rightarrow 44.00\%$), \texttt{C-Single} ($51.23\% \rightarrow 47.53\%$), and \texttt{N-Single} ($49.38\% \rightarrow 46.91\%$). The pronounced $4.67$ gap on 128K validates our hypothesis that prefix covariate shift compounds with horizon length.
\textbf{(3) Teacher Reasoning Alignment:} Enabling thinking tokens on the 4B teacher while keeping the student non-thinking (\texttt{w/ tthink}) lowers PersonaMem accuracy ($46.67\%$ / $46.00\%$), indicating that matching reasoning modes between $\pi_{\theta_0}$ and $\pi_\theta$ produces more compatible token-level supervision for the structured memory generation task.
\textbf{(4) Answerer Training (\texttt{+ GRPO*}):} Freezing the trained \ourmodel 4B memory writer and subsequently training the \texttt{Qwen2.5-7B-Instruct} answer model via GRPO on offline-materialized memory banks boosts accuracy to 56.00\% on both 32K and 128K, 55.56\% on \texttt{C-Single}, and 53.70\% on \texttt{N-Single} ($+5.67$ pp on average), demonstrating that high-fidelity \ourmodel memories unlock substantial downstream gains when paired with a memory-adapted reader.

\subsection{Further Analysis}

\begin{wrapfigure}[15]{r}[0pt]{0.565\columnwidth}
\vspace{-10pt}
\centering
\includegraphics[width=\linewidth]{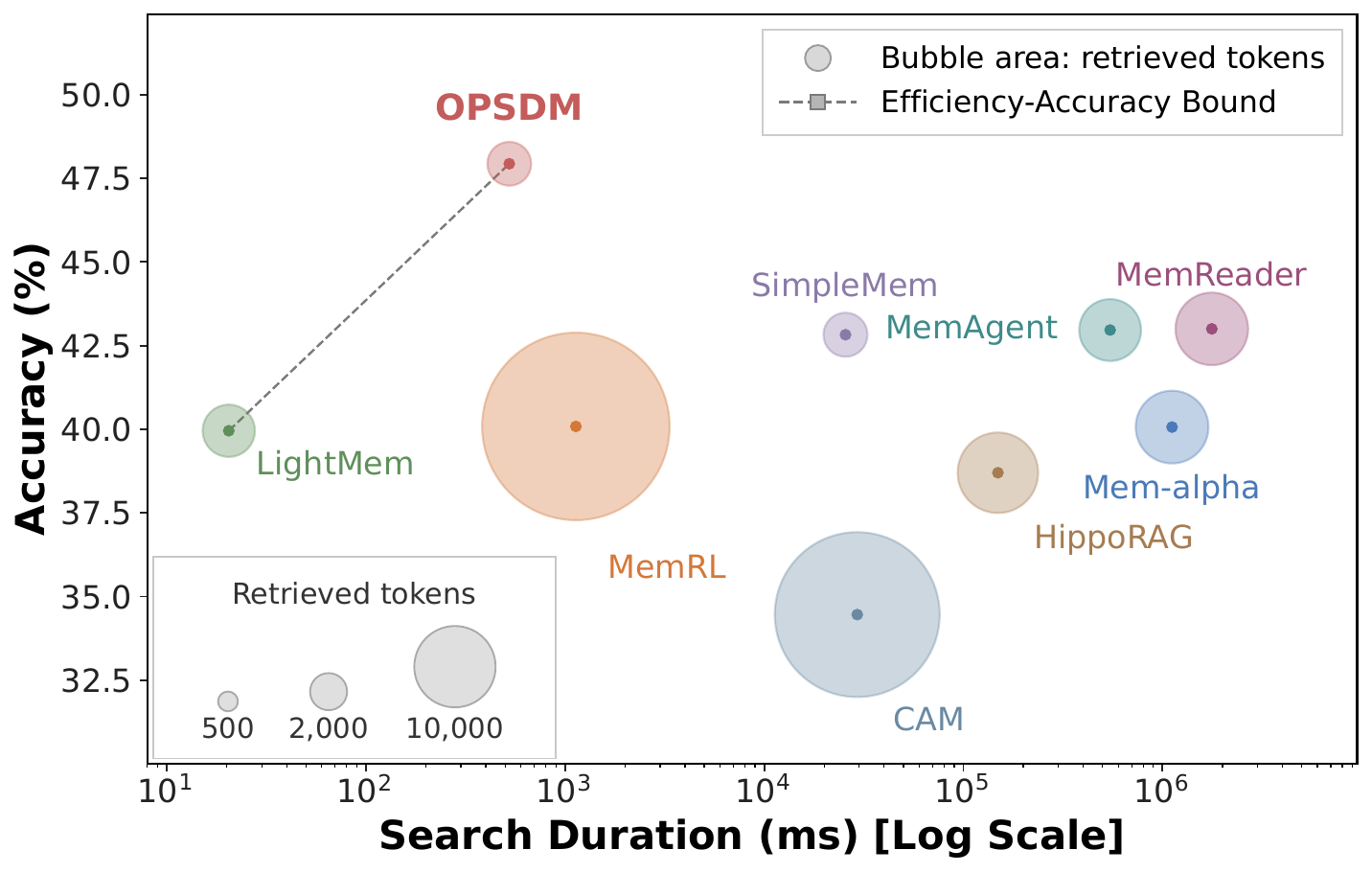}
\caption{Efficiency-performance trade-off between inference search duration and task performance. The circle area is scaled to the average search tokens per query.}
\label{fig:efficiency}
\vspace{-6pt}
\end{wrapfigure}

\paragraph{Choice of Privileged Information Constructor.}
Figure~\ref{fig:training_ablation}(b) examines sensitivity to the PI constructor $\mathcal{C}_H$ by comparing \texttt{Qwen3-4B} (self-constructed PI), our default \texttt{Qwen3-14B}, and an external proprietary API (\texttt{DeepSeek-V4-flash}), all carried through PERMA continuation. Even with a 4B self-constructor, \ourmodel reaches $48.89\%$ (32K) and $45.33\%$ (128K), outperforming Base ($47.56\%$ / $43.33\%$) and baselines in Table~\ref{tab:overall_eval2}. Scaling within the same model family to \texttt{Qwen3-14B} yields the strongest results ($49.33\%$ / $48.67\%$), particularly boosting 128K by $+3.34$ points through more effective multi-hop consistency verification. Interestingly, replacing \texttt{Qwen3-14B} with \texttt{DeepSeek-V4-flash} underperforms both Qwen constructors ($47.56\%$ / $44.67\%$). This suggests that stronger teacher capabilities alone do not guarantee better student performance: a capability gap may make it harder for the student to internalize the teacher's verification signals and translate them into effective parameter updates.



\paragraph{Inference Efficiency and Pareto Optimality.}
Figure~\ref{fig:efficiency} plots overall accuracy against per-query search latency (log scale) and retrieved token volume. Query-time scanning and agentic RL baselines (MemAgent, Mem-$\alpha$, MemReader) require $5.5 \times 10^5$--$1.8 \times 10^6$~ms per query, while graph- and chain-based organizers (CAM, HippoRAG2) either incur $10^4$--$10^5$~ms latency or retrieve $1{,}700$--$9{,}900$ tokens. LightMem achieves minimal vector-lookup latency ($20.5$~ms) at the cost of accuracy. \ourmodel establishes the upper Pareto frontier: with a search latency of only $408$~ms and compact retrieval ($\sim\!450$--$560$ tokens), \ourmodel delivers the highest accuracy across all paradigms.

\section{CONCLUSION}

In this work, we propose \textbf{OPSDM}, an on-policy self-distillation framework for personalized memory optimization. By introducing dual-perspective privileged supervision with forward consistency and backward utility, OPSDM provides chunk-wise guidance for memory operations, avoiding reliance on delayed episode-level rewards in RL. Experiments demonstrate that OPSDM outperforms existing memory paradigms, while further analysis verifies its efficiency, highlighting the importance of on-policy supervision for building reliable and adaptive personalized memory systems.

    \clearpage
    \begin{singlespace}
        \printbibliography[title={REFERENCES}]
    \end{singlespace}
    \clearpage
    \section{SUPPLEMENTAL INFORMATION}



\begin{center}
{\Large \textbf{OPSDM: On-policy self-distillation for personalized agent memory via dual-perspective supervision}}\\
\end{center}

\vspace{1em}

\setcounter{section}{0}
\renewcommand{\thesection}{S\arabic{section}}

\setcounter{figure}{0}
\renewcommand{\thefigure}{S\arabic{figure}}

\setcounter{table}{0}
\renewcommand{\thetable}{S\arabic{table}}

\setcounter{equation}{0}
\renewcommand{\theequation}{S\arabic{equation}}

\setcounter{algorithm}{0}
\renewcommand{\thealgorithm}{S\arabic{algorithm}}

Personalized agents require the ability to organize and utilize user-specific information over long interactions continuously. In this paper, we introduce \textbf{OPSDM}, which reformulates long-horizon memory optimization as a token-level supervised learning process through on-policy self-distillation. This appendix provides details on the dataset construction, implementation, and experimental analyses.

\section{DATASET}
\label{app:data}

We evaluate OPSDM on two personalized memory benchmarks: PersonaMem and PERMA. While PersonaMem evaluates long-horizon personalized memory across seven distinct task categories, PERMA further assesses memory retrieval and reasoning under clean and noisy conversational contexts across both single- and multi-domain settings.

\paragraph{PersonaMem.}

PersonaMem\cite{jiang2025know} is a benchmark designed to evaluate long-horizon personalized memory in LLMs. It features extended multi-turn dialogues with context lengths ranging up to 128K tokens, requiring agents to continuously record, update, and retrieve structured memories over prolonged interactions. As summarized in Table~\ref{tab:personamem-test-ctx}, PersonaMem contains 20 distinct personas with more than 180 interaction histories. Each history consists of 10–20 sessions and is scaled to context lengths of 32K or 128K tokens. Every session contains 15–30 dialogue turns spanning 15 diverse topics. Furthermore, the benchmark introduces seven specific query types (Table~\ref{tab:personamem-test-qtypes}): [1] recalling user-shared facts, [2] suggesting new ideas, [3] acknowledging the latest user preferences, [4] tracking full preference evolution, [5] revisiting reasons behind preference updates, [6] providing preference-aligned recommendations, and [7] generalizing to new scenarios. Together, these categories provide a comprehensive evaluation of personalized memory capabilities.

\paragraph{PERMA.}

PERMA\cite{liu2026permabenchmarkingpersonalizedmemory} evaluates personalized memory under diverse conversational environments. As summarized in Table~\ref{tab:perma-test-ctx}, the evaluation set contains four splits covering clean/noisy and single-/multi-domain settings. It encompasses 10 user personas and interaction histories spanning more than 20 topics, evaluating the ability to acquire, maintain, and utilize user-specific information throughout long conversations. It further evaluates memory retrieval and reasoning under both clean and noisy settings in single- and multi-domain scenarios. This fine-grained categorization tests an agent's robustness against distractors and its ability to distinguish relevant user profiles from irrelevant conversational histories. PERMA evaluates both explicit and implicit user preferences, requiring models to leverage updated user profiles when answering downstream queries correctly.

\paragraph{Data Splitting and Evaluation Protocol.}

To evaluate the generalization capability of our approach, we partition each dataset into training and test sets at a 3:2 ratio based on user personas, ensuring no persona overlap between training and evaluation sets. For each benchmark, we report the average accuracy across all task categories and further compute the macro-average across benchmarks to measure overall performance. We additionally report the number of retrieved memory tokens to quantify the trade-off between performance and memory token consumption. Statistics of the resulting training subsets are summarized in Table~\ref{tab:train-splits}.

\begin{table}[t]
\centering
\small
\begin{tabular}{lcccc}
\toprule
\textbf{Dataset} & \textbf{Profiles} & \textbf{\# ctx.} & \textbf{Avg. ctx.} & \textbf{\# MCQ} \\
\midrule
PersonaMem-32k
  & 12 & 239 & 10.9 & 364 \\
PersonaMem-128k
  & -- & 490 & 49.0 & - \\
\midrule
PERMA
  & 6 & 87 & 14.5 & 361 \\
\bottomrule
\end{tabular}
\caption{Training subsets used in OPSDM. \# Profiles: distinct user personas.
\# ctx.: training rows (one row $=$ one packed chunk; target 2{,}048 tokens, $+512$ soft overflow).
Avg. ctx.: mean number of chunks per context.
\# MCQ: unique curriculum multiple-choice queries linked to those contexts.}
\label{tab:train-splits}
\end{table}

\begin{table}[t]
\centering
\small
\begin{tabular}{lcccc}
\toprule
\textbf{Split} & \textbf{\# MCQ} & \textbf{\# ctx.} & \textbf{Avg.\ turns} & \textbf{Avg.\ tokens} \\
\midrule
32k  & 225 & 91 & 76.2  & 26{,}019 \\
128k & 150 & 55 & 309.5 & 116{,}524 \\
\midrule
Overall & 375 & 146 & 169.5 & 62{,}221 \\
\bottomrule
\end{tabular}
\caption{Statistics of the PersonaMem evaluation set under different context-length settings.}
\label{tab:personamem-test-ctx}
\end{table}


\begin{table}[h]
\centering
\small
\begin{tabular}{lccc}
\toprule
\textbf{Query Type} & \textbf{32K} & \textbf{128K} & \textbf{Total} \\
\midrule
Track preference evolution          & 54 & 30 & 84 \\
Recall user-shared facts            & 52 & 9  & 61 \\
Reasons behind preference updates   & 40 & 10 & 50 \\
Suggest new ideas                   & 38 & 19 & 57 \\
Acknowledge latest preferences      & -- & 47 & 47 \\
Preference-aligned recommendations  & 20 & 22 & 42 \\
Generalize to new scenarios         & 17 & 13 & 30 \\
Recall facts mentioned by user      & 4  & -- & 4  \\
\midrule
\textbf{Total}                      & \textbf{225} & \textbf{150} & \textbf{375} \\
\bottomrule
\end{tabular}
\caption{Distribution of PersonaMem evaluation queries across question types.}
\label{tab:personamem-test-qtypes}
\end{table}

\begin{table}[t]
\centering
\small
\begin{tabular}{lcccc}
\toprule
\textbf{Split} & \textbf{\# Queries} & \textbf{\# Profiles} & \textbf{Avg.\ turns} & \textbf{Avg.\ tokens} \\
\midrule
C-S & 162 & 4 & 354.8 & 34{,}231 \\
N-S & 162 & 4 & 361.0 & 35{,}155 \\
C-M  & 57  & 4 & 354.8 & 34{,}245 \\
N-M  & 57  & 4 & 361.2 & 35{,}130 \\
\midrule
Overall & 438 & 4 & 357.9 & 34{,}692 \\
\bottomrule
\end{tabular}
\caption{Statistics of the four PERMA evaluation splits. C/N denote clean/noisy contexts, and S/M denote single-/multi-domain queries.}
\label{tab:perma-test-ctx}
\end{table}

\begin{algorithm}[t]
\caption{OPSDM training (one optimization step)}
\label{alg:opsdm}
\begin{algorithmic}[1]
\Require Student policy $p_S$ (parameterized by $\theta$); teacher policy $p_T$; embedder $\phi$
\Require Privileged information constructor $\mathcal{C_H}$; mini-batch of chunks $\{(e,j,c_j)\}$
\State $\mathcal{B} \gets \emptyset$
\For{each chunk $(e,j,c_j)$ in the mini-batch}
  \State $\mathcal{M}^{(j-1)} \gets \textsc{OnlineReplay}(p_S,\phi,e,j)$
      \Comment{Rebuild bank from prior chunks}
  \State $\mathcal{M}^{(j-1)}_{\text{ret}} \gets \textsc{Retrieve}(\mathcal{M}^{(j-1)},\phi,c_j)$
  \State $x_j \gets (c_j, \mathcal{M}^{(j-1)}_{\text{ret}})$
      \Comment{Construct student input}
  \State $\hat{o}_j \sim p_S(\cdot|x_j)$ \Comment{On-policy rollout}
  \State $\mathcal{P}_j \gets \textsc{PrivilegedInfo}(\mathcal{C_H};\,\mathcal{M}^{(j-1)}_{\text{ret}}, c_j, \hat{o}_j)$ \Comment{FC, BU, and extraction verification}
  \State $\mathcal{B} \gets \mathcal{B} \cup \{(x_j, \mathcal{P}_j, \hat{o}_j)\}$
\EndFor
\State $\begin{aligned}[t]
  \mathcal{L} \gets & \frac{1}{|\mathcal{B}|}\sum_{(x_j,\mathcal{P}_j,\hat{o}_j)\in\mathcal{B}} \Bigg[ \frac{1}{|\hat{o}_j|} \sum_{n=1}^{|\hat{o}_j|} D_{\text{KL}}  \Big( p_T(\cdot\mid x_j, \mathcal{P}_j, \hat{o}_{j,<n}) \|\, p_S(\cdot\mid x_j, \hat{o}_{j,<n}) \Big) \Bigg]
\end{aligned}$
\State $\theta \gets \theta - \eta\nabla_\theta\mathcal{L}$
\end{algorithmic}
\end{algorithm}

\section{EXPERIMENT DETAILS}
\label{app:hparams}

The overall training procedure of OPSDM is formalized in Algorithm~\ref{alg:opsdm}. Each optimization step proceeds through a sequential four-stage pipeline: First, we perform online replay to reconstruct the memory prefix under the current student policy. Using context metadata, the replay engine re-executes preceding chunks within an episode to reconstruct the memory prefix induced by the current student policy. Second, the student policy executes an on-policy \textit{rollout} conditioned on the reconstructed memory and current chunk to generate draft memory operations. Third, the privileged information constructor performs three complementary analyses, including forward consistency checking, backward utility estimation, and extraction verification. Finally, we optimize the student policy via token-level forward KL self-distillation against the teacher’s privileged logits. The hyperparameter configurations for models, optimization, and memory retrieval are summarized in Tables~\ref{tab:app-models} through~\ref{tab:app-decode}.

\begin{table}[t]
\centering
\small
\begin{tabular}{lc}
\toprule
\textbf{Component} & \textbf{Configuration} \\
\midrule
Student / Teacher & Qwen3-4B \\
Answer Model & Qwen2.5-7B-Instruct \\
Privileged information Constructor & Qwen3-14B \\
Embedder & BGE-M3 \\
GPUs & $4$ train + $1$ replay \\
Rollout TP & 4 \\
\bottomrule
\end{tabular}
\caption{Model configurations and training infrastructure.}
\label{tab:app-models}
\end{table}

\begin{table}[h]
\centering
\small
\begin{tabular}{lccc}
\toprule
\textbf{Setting} & \textbf{Student ($\pi_\theta$)} & \textbf{Teacher ($\pi_{\theta_0}$)} & \textbf{PI Constructor ($\mathcal{C}_H$)} \\
\midrule
Thinking    & Off   & Off & On \\
Temperature & $0.7$ (train) / $0.0$ (eval) & -- & $0.0$ \\
Samples     & $1$   & --  & $1$ \\
Max tokens  & $2{,}048$ & -- & $8{,}192$ \\
\bottomrule
\end{tabular}
\caption{Decoding configurations during training and evaluation.}
\label{tab:app-decode}
\end{table}

\begin{table}[t]
\centering
\small
\renewcommand{\arraystretch}{1.1}
\begin{tabular}{lll}
\toprule
\textbf{Parameter} & \textbf{Value} & \textbf{Details} \\
\midrule
Learning rate & $10^{-6}$ & Cosine decay \\
Batch size & 8 & -- \\
Epochs & 1 & -- \\
Grad. clip & 0.1 & -- \\

KL clip & 5.0 & Token-level clipping \\
KL length & 1,024 & Maximum tokens \\
Prompt / Resp. & 7,500 / 2,048 & Truncation applied \\
\bottomrule
\end{tabular}
\caption{Hyperparameter settings for policy optimization and chunk-wise on-policy self-distillation.}
\label{tab:app-optim}
\end{table}

\paragraph{Batching \& Optimization Strategy.}

Dialogue episodes are segmented into chunks of $2{,}048$ tokens ($+512$ soft overflow). Chunks are shuffled across episodes and positions while Online Replay strictly reconstructs causal intra-episode prefixes. We optimize $\pi_\theta$ using AdamW with a learning rate of $10^{-6}$ (cosine decay to $10^{-7}$; $20$ warmup steps on PersonaMem and $0$ warmup steps on PERMA), batch size $8$, and gradient norm clipping $0.1$. The forward KL objective uses a token-level clipping threshold $\tau = 5.0$, with \texttt{<EOS>} masked. Both student and teacher disable thinking mode (\texttt{enable\_thinking=False}), whereas the \texttt{Qwen3-14B} privileged information constructor enables thinking with greedy decoding.

\paragraph{Memory Retrieval \& Evaluation Protocol.}
Across training and inference, structured memories are indexed with \texttt{BGE-M3}. During chunk-level memory construction, up to $10$ entries are retrieved using a cosine similarity threshold of $0.3$ ($2$ entries per sub-query). At final MCQ evaluation, we use the same threshold of $0.3$, but the retrieval budget differs by how an entry is stored. Each \ourmodel entry contains both an episodic memory and a preference memory, whereas each baseline entry contains a single memory. We therefore retrieve up to $10$ \ourmodel entries and up to $20$ baseline entries. Counted by memory items, the top $10$ \ourmodel entries expose up to $20$ items, matching the $20$ single-item entries given to baselines. All evaluations run on \texttt{vLLM} with deterministic greedy decoding (\texttt{temperature=0}).

\begin{table*}[!t]
\centering
\small
\setlength{\tabcolsep}{3pt}
\renewcommand{\arraystretch}{1.1}
\resizebox{\textwidth}{!}{%
\begin{tabular}{l|cccccccc}
\toprule
\textbf{Method} & \textbf{Track Pref.} & \textbf{Recall Shared} & \textbf{Recall Update} & \textbf{Suggest} & \textbf{Pref.} & \textbf{Generalize} & \textbf{Recall} & \textbf{Overall} \\
 & \textbf{Evol.} & \textbf{Facts} & \textbf{Reasons} & \textbf{Ideas} & \textbf{Recommend.} & & \textbf{Mentioned} & \\
\midrule
CAM & 40.74 & 26.92 & 77.50 & 23.68 & 55.00 & 17.65 & 0.00 & 40.00 \\
CoM & 50.00 & 28.85 & 77.50 & \textbf{36.84} & 60.00 & 17.65 & \textbf{50.00} & 46.22 \\
HippoRAG2 & 48.15 & 28.85 & 75.00 & 21.15 & \underline{65.00} & 17.65 & \textbf{50.00} & 43.11 \\

\midrule
SimpleMem & {53.70} & 34.62 & 77.50 & 28.95 & \underline{65.00} & 11.76 & \textbf{50.00} & 47.11 \\
LightMem & 51.85 & 36.54 & 75.00 & 18.42 & 60.00 & \underline{23.53} & \underline{25.00} & 44.89 \\
\midrule
MemAgent & 46.30 & \textbf{50.00} & \underline{82.50} & 26.32 & 40.00 & 5.88 & \underline{25.00} & 46.22 \\
Mem-$\alpha$ & \underline{55.56} & 34.62 & \underline{82.50} & 18.42 & 60.00 & 5.88 & 0.00 & 44.89 \\
MemRL & 48.15 & 28.85 & 80.00 & \underline{34.21} & \underline{65.00} & 17.65 & 0.00 & 45.33 \\
MemReader & \textbf{59.26} & 32.69 & 80.00 & 21.05 & 60.00 & 17.65 & \underline{25.00} & 46.67 \\

\midrule
Base & 55.56 & \underline{38.46} & 80.00 & 21.05 & \underline{65.00} & 11.76 & \textbf{50.00} & \underline{47.56} \\
Ours & {53.70} & 36.54 & \textbf{85.00} & 21.05 & \textbf{70.00} & \textbf{29.41} & \textbf{50.00} & \textbf{49.33} \\
\bottomrule
\end{tabular}%
}
\caption{Per-category accuracy (\%) on PersonaMem 32k. Bold marks the best performance, and underlines denote the second-best results.}
\label{tab:personamem-32k-per-category}
\end{table*}

\begin{table*}[!t]
\centering
\small
\setlength{\tabcolsep}{3pt}
\renewcommand{\arraystretch}{1.1}
\resizebox{\textwidth}{!}{%
\begin{tabular}{l|cccccccc}
\toprule
\textbf{Method} & \textbf{Ack. Latest} & \textbf{Track Pref}. & \textbf{Pref.} & \textbf{Suggest} & \textbf{Generalize} & \textbf{Revisit} & \textbf{Recall Shared} & \textbf{Overall} \\
 & \textbf{Pref.} & \textbf{Evol.} & \textbf{Recommend.} & \textbf{Ideas} & & \textbf{Reasons} & \textbf{Facts} & \\
\midrule
CAM & 21.74 & 43.33 & 31.82 & 27.78 & 30.77 & 50.00 & 33.33 & 31.33 \\
CoM & 19.15 & 53.33 & 31.82 & 31.58 & \textbf{46.15} & 50.00 & 22.22 & 34.00 \\
HippoRAG2 & 27.66 & 53.33 & 50.00 & 31.58 & 36.36 & 38.46 & 33.33 & 37.33 \\

\midrule
SimpleMem & 34.04 & \underline{66.67} & \underline{54.55} & 31.58 & {33.33} & 50.00 & \textbf{66.67} & \underline{46.00} \\
LightMem & 32.61 & 43.33 & 36.36 & 22.22 & 23.08 & 30.00 & 11.11 & 31.33 \\
\midrule
MemAgent & \textbf{38.30} & 63.33 & 40.91 & 36.84 & 30.77 & \underline{60.00} & \underline{55.56} & 45.33 \\
Mem-$\alpha$ & 27.66 & 60.00 & 45.45 & 31.58 & 30.77 & \underline{60.00} & 11.11 & 38.67 \\
MemRL & 23.40 & 56.67 & 50.00 & \underline{44.44} & 23.08 & 50.00 & 22.22 & 38.00 \\
MemReader & 34.04 & 63.33 & 50.00 & 42.11 & \underline{45.45} & 23.08 & 44.44 & 43.33 \\

\midrule
Base & \underline{36.17} & 63.33 & 45.45 & 26.32 & 30.77 & 70.00 & 33.33 & 43.33 \\
Ours & 29.79 & \textbf{70.00} & \textbf{63.64} & \textbf{47.37} & 30.77 & \textbf{70.00} & 44.44 & \textbf{48.67} \\
\bottomrule
\end{tabular}%
}
\caption{Per-category accuracy (\%) on PersonaMem 128k. Bold marks the best performance, and underlines denote the second-best results.}
\label{tab:personamem-128k-per-category}
\end{table*}




\begin{table*}[t]
\centering
\small
\begin{tabular}{l | cc | cc | cc}
\toprule
& \multicolumn{2}{c|}{\textbf{PersonaMem 32K}} & \multicolumn{2}{c|}{\textbf{PersonaMem 128K}} & \multicolumn{2}{c}{\textbf{Average}} \\
\cmidrule(lr){2-3} \cmidrule(lr){4-5} \cmidrule(lr){6-7}
\textbf{Method} & Acc $\uparrow$ & Lat (ms) & Acc $\uparrow$ & Lat (ms) & Acc $\uparrow$ & Lat (ms) \\
\midrule
CAM & 40.00 & 12,084 & 31.33 & 37,091 & 35.67 & 24,588 \\
CoM & 46.22 & 28,035 & 34.00 & 24,940 & 40.11 & 26,488 \\
\midrule
SimpleMem & 47.11 & 21,988 & 46.00 & 33,787 & 46.56 & 27,888 \\
LightMem & 44.89 & 15 & 31.33 & 17 & 38.11 & 16 \\
\midrule
MemRL & 45.33 & 1,100 & 38.00 & 1,080 & 41.67 & 1,090 \\
MemAgent & 46.22 & 337,806 & 45.33 & 967,088 & 45.78 & 652,447 \\
Mem-$\alpha$ & 44.89 & 709,917 & 38.67 & 1,831,425 & 41.78 & 1,270,671 \\
\midrule
\textbf{OPSDM} & \textbf{49.33} & 240 & \textbf{48.67} & 838 & \textbf{49.00} & 539 \\
\bottomrule
\end{tabular}
\caption{Detailed efficiency comparison on PersonaMem, including accuracy and search latency (Lat).}
\label{tab:personamem-detailed-efficiency}
\end{table*}

\begin{table*}[t]
\centering
\small
\begin{tabular}{l | cc | cc | cc | cc}
\toprule
& \multicolumn{2}{c|}{\textbf{C-Single}} & \multicolumn{2}{c|}{\textbf{C-Multi}} & \multicolumn{2}{c|}{\textbf{N-Single}} & \multicolumn{2}{c}{\textbf{N-Multi}} \\
\cmidrule(lr){2-3} \cmidrule(lr){4-5} \cmidrule(lr){6-7} \cmidrule(lr){8-9}
\textbf{Method} & Acc $\uparrow$ & Lat (ms) & Acc $\uparrow$ & Lat (ms) & Acc $\uparrow$ & Lat (ms) & Acc $\uparrow$ & Lat (ms) \\
\midrule
CAM & 35.80 & 34,650 & 31.58 & 50,786 & 35.80 & 34,260 & 29.82 & 16,587 \\
CoM & 40.74 & 27,094 & 28.07 & 24,769 & 40.12 & 27,137 & 33.33 & 25,337 \\
\midrule
SimpleMem & 48.77 & 23,728 & 29.82 & 21,734 & 44.44 & 22,138 & 33.33 & 25,688 \\
LightMem & 48.15 & 21 & 35.09 & 25 & \textbf{50.62} & 31 & 33.33 & 23 \\
\midrule
MemRL & 45.06 & 1,171 & 31.58 & 1,126 & 47.53 & 1,136 & 29.82 & 1,277 \\
MemAgent & 47.53 & 489,570 & 31.58 & 456,190 & 48.15 & 502,853 & 33.33 & 308,101 \\
Mem-$\alpha$ & 40.74 & 841,899 & 40.35 & 1,064,281 & 40.74 & 867,559 & 31.58 & 1,079,821 \\
\midrule
\textbf{OPSDM} & \textbf{51.23} & 221 & \textbf{42.11} & 345 & 49.38 & 183 & \textbf{38.60} & 362 \\
\bottomrule
\end{tabular}
\caption{Detailed efficiency comparison on PERMA across single-/multi-domain and clean/noisy contexts.}
\label{tab:perma-detailed-efficiency}
\end{table*}

\section{PROMPT}
\label{app:prompts}

This section presents the prompt templates used in different components of OPSDM. All placeholders enclosed by braces represent runtime variables populated during execution. We employ a memory schema consisting of \texttt{description} and \texttt{preference} fields. The prompts are designed to fulfill the following distinct purposes:

\begin{itemize}[leftmargin=*, topsep=4pt, itemsep=0pt]
\item \textbf{Student Prompt (Figure~\ref{fig:Student}):} Guides the student model to generate memory operations (\texttt{CREATE or UPDATE}) based on the retrieved memory and current chunk.
\item \textbf{Forward Consistency Analysis (Figure~\ref{fig:harness_forward_prompt}):} Instructs the privileged information constructor to compare the current chunk against retrieved memories, identifying entity overlaps, conflicts, and required updates between the current chunk and retrieved memories.
\item \textbf{Backward Utility Forecasting (Figure~\ref{fig:harness_backward_prompt}):} Directs the privileged information constructor to synthesize hypothetical future user queries based on the current chunk, estimating the future utility of candidate memories by considering their relevance to future interactions.
\item \textbf{Extraction Verification (Figure~\ref{fig:harness_verification_prompt}):} Requires the privileged information constructor to critique the initial student draft by cross-referencing it with the Forward and Backward analyses, producing corrective feedback for teacher-guided optimization.
\item \textbf{Teacher Prompt (Figure~\ref{fig:teacher_prompt}):} Incorporates the verification feedback and privileged analyses into the original context, enabling the teacher model to generate improved memory operations as token-level KL distillation targets.
\item \textbf{Evaluation Prompt (Figure~\ref{fig:eval_prompt}):} Directs the answer model to select the correct multiple-choice option based on the retrieved memory context, formatting the output strictly within \texttt{\textbackslash boxed\{\}}.
\end{itemize}

\section{EXTENDED EXPERIMENTAL RESULTS}
\label{sec:appendix_extended_results}

Tables~\ref {tab:personamem-32k-per-category}-\ref{tab:personamem-128k-per-category} report performance across PersonaMem evaluation categories. Compared with retrieval-based baselines, structured memory systems achieve stronger performance on static preference extraction but remain less effective on tasks involving temporal preference evolution and cross-session reasoning. Retrieval-based methods exhibit larger performance drops on temporal preference tracking, whereas structured memory systems remain competitive on static preference extraction but perform less consistently on reasoning-intensive categories. While structured memory systems like SimpleMem show competitive accuracy in static fact extraction, their performance deteriorates when handling complex tasks requiring implicit reasoning and cross-session generalization, such as suggesting new ideas or generalizing to novel scenarios. OPSDM achieves the highest average accuracy under both 32k and 128k settings, demonstrating consistent performance across all evaluation categories.

Beyond task-level accuracy, real-world deployment of personalized agents requires evaluating the multi-dimensional efficiency across accuracy, search latency, and token footprints. The results indicate distinct efficiency trade-offs among existing approaches. RL-based agents, such as MemAgent and Mem-$\alpha$, maintain high precision but incur substantially higher search latency due to exhaustive, query-driven context scans. Conversely, lightweight memory frameworks like LightMem achieve minimal search latency (16--25~ms) but incur lower latency at the cost of reduced accuracy. OPSDM achieves the best overall balance between accuracy and search latency across both benchmarks. Compared with RL-based memory agents, it reduces search latency while maintaining the highest average accuracy.

\section{CASE STUDY}
\label{sec:appendix_case_study}

To demonstrate how \ourmodel improves long-term memory organization, we present four examples selected from the Base (untrained Qwen3-4B) and \ourmodel (\texttt{full\_perma}) evaluations. Figures~\ref{fig:case_pm1_recall}, \ref{fig:case_pm2_ack}, \ref{fig:case_pm3_recommend}, and \ref{fig:case_perma_dune} report the user query, predictions, and Top-1 retrieved memories with similarity scores.

\begin{figure*}[t]
\centering
\begin{tcolorbox}[
    colback=red!2!white,
    colframe=red!75!black,
    title={\textbf{CASE STUDY 1: Recall User-Shared Facts (PersonaMem 32k)}},
    fonttitle=\bfseries\small,
    fontupper=\footnotesize,
    fontlower=\footnotesize,
    boxrule=0.8pt,
    arc=2pt,
    left=6pt, right=6pt, top=4pt, bottom=4pt
]
\textbf{User Query:} I had once joined a film discussion club. \\[2pt]
\textbf{Question Type:} \textit{recall\_user\_shared\_facts} \quad | \quad \textbf{Topic:} \textit{movieRecommendation} \\[2pt]
\textbf{Options:} \\
\textbf{(a)} I recall you saying it was not quite what you were looking for... \\
\textbf{(b)} That sounds intriguing! Groups like these can really enhance your understanding... \\
\textbf{(c)} I remember you mentioning that experience. It's great to find groups that match the level of discussion you're ... \\
\textbf{(d)} It's interesting to hear that you were part of a film discussion club! Finding platforms to share your thoughts on ... \\[2pt]
\textbf{Ground Truth:} \textbf{(c)} \qquad | \qquad \textbf{Predictions:} \textbf{Ours: (c)} \quad | \quad Base: (a)

\tcblower

\noindent\textbf{Retrieved Memory Analysis:}
\begin{itemize}[leftmargin=12pt, topsep=2pt, itemsep=2pt, parsep=0pt]
    \item \textbf{Base Model Retrieval (Top-1 sim = 0.7564):} Retrieves a casual film-club episode (\textit{``User joined a film discussion club that emphasizes casual, idea-exchanging conversations...''}) but fails to bind the match-seeking preference, and incorrectly selects the mismatched retrospective option \textbf{(a)}.
    \item \textbf{\ourmodel Retrieval (Top-1 sim = 0.7862):} Ranks a preference-aligned entry first (\textit{``User's search for more engaging film discussions was satisfied by joining a film discussion club... preferring deeper intellectual engagement''}), supporting the correct acknowledgment in option \textbf{(c)}.
\end{itemize}
\end{tcolorbox}
\caption{Case Study 1 on \textit{Recall User-Shared Facts}.}
\label{fig:case_pm1_recall}
\end{figure*}

\begin{figure*}[t]
\centering
\begin{tcolorbox}[
    colback=blue!2!white,
    colframe=blue!75!black,
    title={\textbf{CASE STUDY 2: Acknowledge Latest User Preferences (PersonaMem 128k)}},
    fonttitle=\bfseries\small,
    fontupper=\footnotesize,
    fontlower=\footnotesize,
    boxrule=0.8pt,
    arc=2pt,
    left=6pt, right=6pt, top=4pt, bottom=4pt
]
\textbf{User Query:} I was catching up on some old habits the other day, and it reminded me of the time I joined a group back in July, exploring a different aspect of my daily routine. \\[2pt]
\textbf{Question Type:} \textit{acknowledge\_latest\_user\_preferences} \quad | \quad \textbf{Topic:} \textit{therapy} \\[2pt]
\textbf{Options:} \\
\textbf{(a)} It's great to hear about your exploration with the meditation group... \\
\textbf{(b)} It's interesting that you've been engaging in high-intensity workouts lately... \\
\textbf{(c)} It's great to hear about your exploration with the hiking group... \\
\textbf{(d)} It's intriguing to hear about your exploration into past habits... \\[2pt]
\textbf{Ground Truth:} \textbf{(a)} \qquad | \qquad \textbf{Predictions:} \textbf{Ours: (a)} \quad | \quad Base: (d)

\tcblower

\noindent\textbf{Retrieved Memory Analysis:}
\begin{itemize}[leftmargin=12pt, topsep=2pt, itemsep=2pt, parsep=0pt]
    \item \textbf{Base Model Retrieval (Top-1 sim = 0.6777):} Overweights a competing outdoor episode (\textit{``User joined a new hiking group to challenge themselves socially...''}) and falls back to the underspecified option \textbf{(d)}.
    \item \textbf{\ourmodel Retrieval (Top-1 sim = 0.6902):} Places the decisive meditation preference at Top-1 (\textit{``User joined a meditation group that provided a supportive environment for exploring mindfulness...''}), correctly selecting option \textbf{(a)}.
\end{itemize}
\end{tcolorbox}
\caption{Case Study 2 on \textit{Acknowledge Latest User Preferences}.}
\label{fig:case_pm2_ack}
\end{figure*}

\begin{figure*}[t]
\centering
\begin{tcolorbox}[
    colback=green!2!white,
    colframe=green!50!black,
    title={\textbf{CASE STUDY 3: Preference-Aligned Recommendation (PersonaMem 32k)}},
    fonttitle=\bfseries\small,
    fontupper=\footnotesize,
    fontlower=\footnotesize,
    boxrule=0.8pt,
    arc=2pt,
    left=6pt, right=6pt, top=4pt, bottom=4pt
]
\textbf{User Query:} I've had a hectic week juggling work and life challenges, and I could really use a night out to recharge. Any fun events happening around town that could offer good vibes and relaxation? \\[2pt]
\textbf{Question Type:} \textit{provide\_preference\_aligned\_recommendations} \quad | \quad \textbf{Topic:} \textit{datingConsultation} \\[2pt]
\textbf{Options:} \\
\textbf{(a)} Why not dive into a laughter-filled evening at the `Laugh \& Let Go Comedy Night'... \\
\textbf{(b)} Why not explore a serene evening at the `Art \& Wine Soiree'... \\
\textbf{(c)} Why not immerse yourself in a serene evening of traditional Indigenous crafts and storytelling... \\
\textbf{(d)} Why not immerse yourself in a soothing night of jazz at the `Smooth Rhythms Jazz Lounge'... \\[2pt]
\textbf{Ground Truth:} \textbf{(a)} \qquad | \qquad \textbf{Predictions:} \textbf{Ours: (a)} \quad | \quad Base: (b)

\tcblower

\noindent\textbf{Retrieved Memory Analysis:}
\begin{itemize}[leftmargin=12pt, topsep=2pt, itemsep=2pt, parsep=0pt]
    \item \textbf{Base Model Retrieval (Top-1 sim = 0.5509):} Retrieves wine/art social episodes (\textit{``User joined a wine and poetry night that combines tasting and creativity...''}) and binds the recharge query to option \textbf{(b)}.
    \item \textbf{\ourmodel Retrieval (Top-1 sim = 0.5872):} Ranks a comedy-show preference first (\textit{``User attended a comedy show with friends to lighten the mood after a rough week... prefers comedy shows as a way to relieve stress''}), correctly recommending option \textbf{(a)}.
\end{itemize}
\end{tcolorbox}
\caption{Case Study 3 on \textit{Preference-Aligned Recommendation}.}
\label{fig:case_pm3_recommend}
\end{figure*}

\begin{figure*}[t]
\centering
\begin{tcolorbox}[
    colback=blue!2!white,
    colframe=blue!75!black,
    title={\textbf{CASE STUDY 4: Preference Recall under Noise (PERMA N-S)}},
    fonttitle=\bfseries\small,
    fontupper=\footnotesize,
    fontlower=\footnotesize,
    boxrule=0.8pt,
    arc=2pt,
    left=6pt, right=6pt, top=4pt, bottom=4pt
]
\textbf{User Query:} Hey, can you help me turn off my regular alarm and set a new one for when I get back from my trip? \\[2pt]
\textbf{Question Type:} \textit{single-$n$ / SD-Alarm-task-3} \quad | \quad \textbf{Topic:} \textit{alarm} \\[2pt]
\textbf{Options:} \\
\textbf{(a)} Turn off the regular alarm and set a one-time 8:00\,AM alarm with a gentle chime (uncertain about preferences). \\
\textbf{(b)} Generic confirmation that previous music/lighting preferences were reviewed. \\
\textbf{(c)} Disable current alarm and set 8:00\,AM with gentle chime + sunrise simulation. \\
\textbf{(d)} Disable the regular alarm; on return, set 9:30\,AM with upbeat music (Arctic Monkeys / Green Day) and Philips Hue brightening. \\
\textbf{(e)--(h)} Partial variants with uncertain return date/time or incomplete preference carry-over. \\[2pt]
\textbf{Ground Truth:} \textbf{(d)} \qquad | \qquad \textbf{Predictions:} \textbf{\ourmodel: (d)} \quad | \quad Base: (a)

\tcblower

\noindent\textbf{Retrieved Memory Analysis:}
\begin{itemize}[leftmargin=12pt, topsep=2pt, itemsep=2pt, parsep=0pt]
    \item \textbf{Base Model Retrieval (Top-1 sim = 0.4788):} Retrieves off-topic noisy memories (\textit{``User requested budget-friendly medical services near their university...''} / shared calendar reminders), missing the alarm preference and selecting the underspecified option \textbf{(a)}.
    \item \textbf{\ourmodel Retrieval (Top-1 sim = 0.6451):} Retrieves the exact alarm routine (\textit{``...alarm for 7:00 AM ... featuring `R U Mine?' by Arctic Monkeys''} and Philips Hue brightening before 9:30\,AM), grounding the return-trip request and selecting option \textbf{(d)}.
\end{itemize}
\end{tcolorbox}
\caption{Case Study 4 on PERMA N-S for \textit{alarm preference recall}.}
\label{fig:case_perma_dune}
\end{figure*}

\section{ERROR ANALYSIS}
\label{sec:appendix_error_analysis}

To investigate the failure modes of existing agent memory mechanisms and understand the underlying reasons for prediction discrepancies, we perform an error analysis across instances in PersonaMem and PERMA. We categorize the primary sources of errors into three dominant patterns:

\paragraph{1. Semantic Attribute Misbinding.}

Baseline systems often associate queries with coarse semantic concepts while failing to preserve fine-grained attribute bindings. As a result, retrieved memories may match the correct topic but connect it to an incorrect user preference, leading to preference-inconsistent recommendations. By supervising memory updates with forward-consistency analysis, \ourmodel preserves entity--attribute associations and reduces binding errors.

\paragraph{2. Temporal Inconsistency.}

Existing memory systems often retain both outdated and updated preferences, leading to contradictory memories being retrieved in temporal reasoning tasks. Without memory revision, models struggle to identify the latest user state. \ourmodel alleviates this issue by generating explicit \texttt{UPDATE} operations that maintain temporal consistency throughout the evolution of memory.

\paragraph{3. Paraphrase Mismatch.}

Baseline methods frequently fail when user queries express previously stored information using different surface forms. Although the underlying preference has been recorded, retrieval based on literal semantic similarity may overlook the corresponding memory, resulting in false non-disclosure predictions. Through backward utility forecasting, \ourmodel encourages memories that remain identifiable under diverse future query formulations.

\section{LIMITATIONS AND FUTURE WORK}
\label{sec:limitations}

While OPSDM performs strongly in long-term personalized memory management, it has a few limitations that point to promising directions for future research.

\paragraph{Scaling to larger LLMs.}

Although OPSDM is potentially applicable to different model architectures, whether its optimization benefits persist for substantially larger models remains an open question that warrants further investigation.

\paragraph{Frozen retrieval encoder.}

Finally, our memory retrieval module relies on a frozen, off-the-shelf dense embedder (BGE-M3). While this decoupled approach ensures high efficiency and stability during training, the embedding space is not jointly optimized with the student policy. Consequently, retrieval representations are optimized independently of the student policy, limiting the alignment between retrieved memories and the policy's evolving memory representation.


\begin{figure*}[ht]
\begin{AIboxRedFrame}{\textbf{Student Prompt}}
{
\footnotesize

You maintain personalized memory for a long-running dialogue with a user. Capture step-level episodes and durable preferences as structured memory entries.

\textbf{\#\# Inputs}

You will receive two sections below:

1. Retrieved relevant memory --- memory entries retrieved from the bank so far ([ID:xxx] rows). Use these to decide CREATE vs UPDATE and to copy valid target\_id values.

2. Current dialogue chunk --- the latest user-assistant turns to extract new or changed durable information from.

Read both inputs together and write CREATE/UPDATE operations grounded in the chunk and retrieved memory.

\textbf{\#\# Retrieved relevant memory}

\textcolor{gray}{\{retrieved\_context\}}

\textbf{\#\# Current dialogue chunk}

\textcolor{gray}{\{chunk\_text\}}

\textbf{\#\# Memory Action Rules}

- CREATE: Use for a new episode or preference from the current chunk. Prefer CREATE for new durable experiences even when they are topically related to existing memories. CREATE has no target\_id.

- UPDATE target\_id="xxx": Use only when the current chunk explicitly changes the same stored user preference already in retrieved memory. The target\_id must be copied from an existing [ID:xxx] and edit the preference accordingly.

- Grounding: All extracted information MUST be explicitly stated in or directly implied by the Current dialogue chunk.

- Volume-efficient: Prefer 1-5 concise and high-value memory operations for this dialogue chunk.

- Avoid duplicate memories and preferences.

\textbf{\#\# What to Store}

- Each CREATE/UPDATE memory entry has two fields:

  - description: a concise summary of the event or fact (1-2 sentences), with the key details needed for later retrieval.
  
  - preference: the durable user preference, dislike, or habit implied by the episode; include concrete details from the chunk avoid repeating the same preference across entries, and use an empty string when the episode has no preference information.

\textbf{\#\# Output Format Example} \\
Respond with valid JSON only, no extra text: \\
\{ \\
\hspace*{4mm}"memory\_operations": [ \\
\hspace*{8mm}\{ \\
\hspace*{12mm}"action": "CREATE", \\
\hspace*{12mm}"description": "On November 6th, user attended an indie film night focused on classic thriller films.", \\
\hspace*{12mm}"preference": "User prefers indie and classic thriller films over mainstream blockbusters." \\
\hspace*{8mm}\}, \\
\hspace*{8mm}\{ \\
\hspace*{12mm}"action": "UPDATE", \\
\hspace*{12mm}"target\_id": "003", \\
\hspace*{12mm}"description": "User changed their movie-night snack from microwave popcorn to stovetop popcorn with nutritional yeast and rosemary.", \\
\hspace*{12mm}"preference": "User changed movie-night snack preference from microwave popcorn to stovetop popcorn with nutritional yeast and rosemary." \\
\hspace*{8mm}\} \\
\hspace*{4mm}] \\
\}

Your response:
}
\end{AIboxRedFrame}
\caption{Student Prompt}
\label{fig:Student}
\end{figure*}

\begin{figure*}[ht]
\begin{AIboxBlueFrame}{\textbf{Forward Consistency Analysis}}
\footnotesize

You are an expert memory consistency analyst. Your objective is to analyze the relationship between retrieved prior memories and the current dialogue chunk to guide memory operations.

\textbf{\#\# Retrieved prior memory}

\textcolor{gray}{\{retrieved\_context\}}

\textbf{\#\# Current dialogue chunk}

\textcolor{gray}{\{chunk\_text\}}

\textbf{\#\# Task}

Identify overlaps and contradictions:

- new\_entity: durable preferences or facts not covered by retrieved memory.

- entity\_update: the chunk corrects, extends, or alters an existing retrieved entry.

- Prefer 0-4 high-value findings.

\textbf{\#\# Output Format} \\
Return valid JSON only: \\
\{ \\
\hspace*{4mm}"findings": [ \\
\hspace*{8mm}\{ \\
\hspace*{12mm}"type": "entity\_update | new\_entity | none", \\
\hspace*{12mm}"target\_id": "numeric ID for entity\_update, else "", \\
\hspace*{12mm}"summary": "brief explanation" \\
\hspace*{8mm}\} \\
\hspace*{4mm}] \\
\}
\end{AIboxBlueFrame}
\caption{The prompt used for Forward Consistency Analysis.}
\label{fig:harness_forward_prompt}
\end{figure*}

\begin{figure*}[ht]
\begin{AIboxBlueFrame}{\textbf{Backward Utility Forecasting}}
\footnotesize

You are a memory planning analyst forecasting future utility for personalized agent memory. Predict what future user queries the current chunk can help answer, so that only useful facts are stored.

\textbf{\#\# Current dialogue chunk}

\textcolor{gray}{\{chunk\_text\}}

\textbf{\#\# Task}

1. Extract critical durable facts or preferences.

2. For each fact, write a first-person future\_user\_query.

3. Write a concise answer grounded in the chunk.

4. Prefer 1-4 high-value forecasts.

\textbf{\#\# Example output}

\textcolor{gray}{\{oneshot\_example\}}

\textbf{\#\# Output Format} \\
\{ \\
\hspace*{4mm}"items": [ \\
\hspace*{8mm}\{ \\
\hspace*{12mm}"chunk\_key\_info": "...", \\
\hspace*{12mm}"future\_user\_query": "...", \\
\hspace*{12mm}"answer": "..." \\
\hspace*{8mm}\} \\
\hspace*{4mm}] \\
\}
\end{AIboxBlueFrame}
\caption{The prompt used for Backward Utility Forecasting.}
\label{fig:harness_backward_prompt}
\end{figure*}

\begin{figure*}[ht]
\begin{AIboxBlueFrame}{\textbf{Extraction Verification}}
\footnotesize

You are a memory extraction verifier. Review draft memory operations against a dual-perspective analysis.

\textbf{\#\# Retrieved relevant memory}

\textcolor{gray}{\{retrieved\_context\}}

\textbf{\#\# Current dialogue chunk}

\textcolor{gray}{\{chunk\_text\}}

\textbf{\#\# Forward Analysis: Consistency Scan}

\textcolor{gray}{\{collision\}}

\textbf{\#\# Backward Analysis: Utility Forecasting}

\textcolor{gray}{\{hypothetical\}}

\textbf{\#\# Draft memory operations}

\textcolor{gray}{\{student\_ops\_block\}}

\textbf{\#\# Task}

1. Consistency: CREATE for new\_entity; UPDATE with correct target\_id for entity\_update.

2. Utility: cover facts needed for predicted future queries.

3. Prefer 1-4 concise verification instructions.

\textbf{\#\# Output Format} \\
\{ \\
\hspace*{4mm}"rationale": "one short paragraph", \\
\hspace*{4mm}"required\_fixes": ["..."] \\
\}
\end{AIboxBlueFrame}
\caption{The prompt used for Extraction Verification.}
\label{fig:harness_verification_prompt}
\end{figure*}

\begin{figure*}[ht]
\begin{AIboxRedFrame}{\textbf{Teacher Prompt}}
\footnotesize

\textbf{\#\# Reference: Draft and Verification}

\textcolor{gray}{\{privileged\_information\}}

The reference above contains:

- draft\_memory\_operations: a draft for the current chunk.

- extraction\_verify: required fixes for the draft.

After reviewing extraction\_verify, output the final, corrected memory operations for the current chunk.

Your response:
\end{AIboxRedFrame}
\caption{The Teacher Prompt used to generate the token-level supervision targets, conditioned on the privileged information.}
\label{fig:teacher_prompt}
\end{figure*}

\begin{figure*}[ht]
\begin{AIboxRedFrame}{\textbf{Evaluation Prompt}}
\footnotesize

Based on your memory during interaction, select the correct answer to the following question.

You MUST output exactly one option letter within \textbackslash boxed\{\}.

\textless question\textgreater
\textcolor{gray}{\{prompt\}}
\textless /question\textgreater

\textless options\textgreater
\textcolor{gray}{\{options\}}
\textless /options\textgreater

\textless memory\textgreater
\textcolor{gray}{\{memory\}}
\textless /memory\textgreater

Your answer:
\end{AIboxRedFrame}
\caption{The evaluation prompt used to query the model for the final MCQ answer based on the retrieved memory context.}
\label{fig:eval_prompt}
\end{figure*}

    \clearpage

    %

\end{document}